\documentclass[10pt,twocolumn,letterpaper]{article}
\usepackage[pagenumbers]{cvpr} 

\definecolor{cvprblue}{rgb}{0.21,0.49,0.74}
\usepackage[pagebackref,breaklinks,colorlinks,allcolors=cvprblue]{hyperref}
\usepackage{makecell}
\usepackage{float}
\usepackage[skins,breakable]{tcolorbox}
\usepackage{multirow}
\usepackage{colortbl}
\usepackage{fontawesome5}
\usepackage{algorithm,algpseudocode}
\def\confName{CVPR}
\def\confYear{2027}
\definecolor{projectlink}{HTML}{34495E}

\definecolor{titleblue}{HTML}{2F6191}
\definecolor{sjtuicon}{HTML}{A62639}
\definecolor{hkuicon}{HTML}{246451}

\newcommand{\affilicon}[1]{%
    {\small\textcolor{#1}{\faUniversity}}\enspace
}

\title{MiniMax-H3 on \textcolor{titleblue}{Ascend NPUs}:\\
       Comprehensive Optimization for Efficient Deployment}

\makeatletter
\author{%
Yunfeng Wu\textsuperscript{1,2,}\thanks{Equal contribution.}\quad
Liwei Xu\textsuperscript{1,}\footnotemark[1]\quad
Zihao He\textsuperscript{1}\quad
Songhua Liu\textsuperscript{1,}\thanks{Corresponding author (\texttt{liusonghua@sjtu.edu.cn}).}\\[2pt]
    \textsuperscript{1}\,\affilicon{sjtuicon}%
    School of Artificial Intelligence, Shanghai Jiao Tong University\\
    \textsuperscript{2}\,\affilicon{hkuicon}%
    The University of Hong Kong\\[4pt]
    {\normalfont\large
     \href{https://willwu111.github.io/MiniMax-H3-on-Ascend-NPUs/}{%
         \textcolor{projectlink}{{\normalsize\faGlobe}\enspace Project Page}%
     }}%
}
\makeatother
\usepackage{cuted}

\begin{document}
\maketitle


\begin{strip}
    \centering
    \vspace{-1.9cm}
    \includegraphics[width=\textwidth]{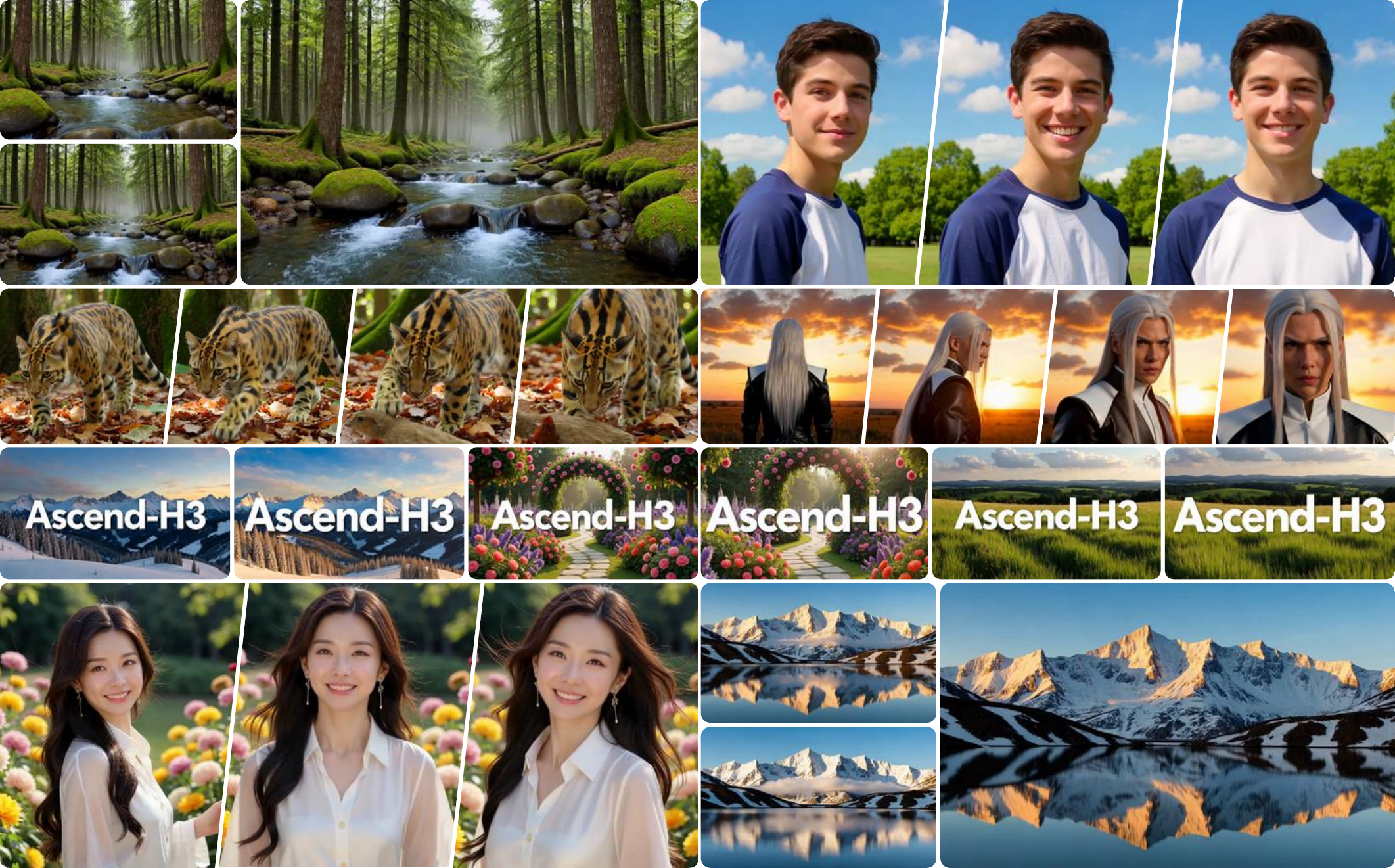}

    \captionsetup{hypcap=false}
        \vspace{-0.2cm}
    \captionof{figure}{
    Visually appealing text-to-video results generated by our \textbf{Ascend-H3}. The examples cover
    a diverse range of scenes, including close-up portraits, large motions,
    science-fiction effects, and landscapes. 
    }
        \vspace{-0.1cm}
    \label{fig:teaser}
    \captionsetup{hypcap=true}
\end{strip}

\vspace{-0.7cm}

\begin{abstract}

We propose Ascend-H3, a full-stack acceleration framework for MiniMax-H3 on NPU, involving sparse kernel designs, generation pipelines, parallelism strategies, \textit{etc}. 
First, Video Sparse Attention (VSA) accelerates attention on GPU through dynamic block selection, but its GPU-oriented tiling yields scattered KV accesses and fragmented tiles on Ascend NPUs, limiting Cube utilization. 
To address these drawbacks, we redesign the VSA kernel to process selected KV blocks in groups and pack fragmented blocks into dense tiles suited to the NPU’s Cube units. 
Second, we identify a trade-off in conventional coarse-to-fine generation: mild refinement can preserve the draft’s layout while failing to recover fine structures that native high-resolution generation can produce, whereas stronger refinement can disrupt the original composition. 
We argue that a self-contained coarse layout is necessary for the refinement stage to recover high-resolution detail with only fine-grained corrections. 
To bring the best of both worlds, we therefore propose (1) cross-resolution distribution-matching distillation to improve coarse layouts under the guidance of a native high-resolution teacher, and (2) a Bézier-inspired refinement mechanism that restores fine details while preserving the draft’s composition. 
Moreover, we improve inference efficiency through device-count-aware communication scheduling, layer pruning, quantization, and AdaLN precomputation. Experiments on a single Ascend 910B NPU show that Ascend-H3 achieves \(24.7\times\) and \(66.3\times\) speedups over MiniMax-H3 for 124- and 345-frame videos, respectively. Ascend-H3 also runs on a Huawei smartphone NPU and outperforms recent state-of-the-art baselines in generation quality. 

\vspace{-0.5cm}

\end{abstract}    
\section{Introduction}
\label{sec:intro}
\vspace{-0.15cm}

\begin{figure*}[t]
    \centering
    \includegraphics[width=\textwidth]{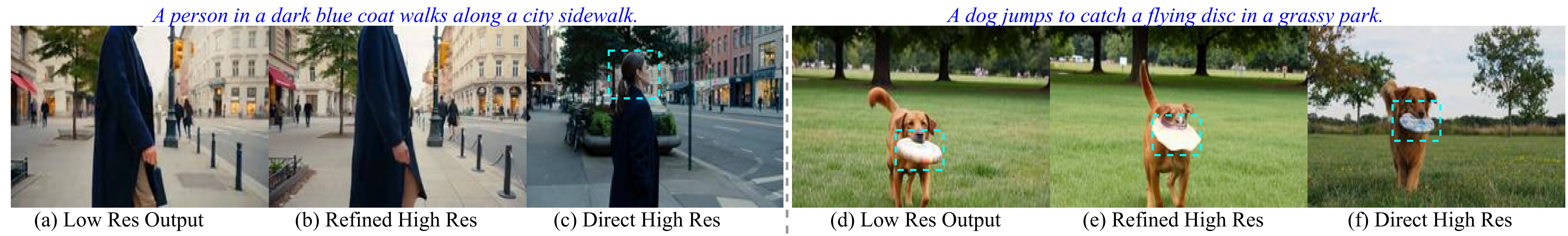}
    \vspace{-0.3cm}
    \caption{
    Motivation for Ascend-H3. Compositional errors in a
    low-resolution draft can persist after refinement \textbf{(Left)}, while
    refinement may also alter a coherent draft \textbf{(Right)}. 
    }
    \label{fig:Motivation}

    \vspace{-0.5cm}
\end{figure*}

Video diffusion models have made substantial progress in
generating high-quality videos with coherent visual content and
motion~\cite{kong2024hunyuanvideo,wan2025wan,yang2025cogvideox,
chen2024videocrafter2,ma2024latte,hacohen2024ltxvideo,wu2025freeswimrevisitingslidingwindowattention,wu2026vibeultrahighresolutionvideosynthesis}.
Among them, MiniMax-H3~\cite{minimax2026h3} demonstrates strong
joint audio-video generation quality, but its 33 billion
parameters and iterative denoising process make inference
computationally expensive. Efficient deployment therefore
requires optimizations across both the inference system and the
generation algorithm.


We present \textbf{Ascend-H3}, a full-stack inference pipeline
for Ascend NPUs that combines optimized operators with efficient
algorithmic design. On GPUs, sparse attention methods
~\cite{xi2025sparsevideogenacceleratingvideo,
yang2025sparsevideogen2,han2026veda,
xia2025adaspa,zhang2025slidingtile,li2025radial,
sun2025vorta,hu2026dfsattn,chen2026sparsevdit}
accelerate video generation by reducing attention computation.
Among them, VSA~\cite{zhang2025vsa} dynamically selects important
KV blocks for fine-grained attention computation. On
NPUs, however, the selected KV64 blocks may be scattered in
memory and do not directly match the backend's KV128 computation
tiles, leading to inefficient data movement and low tile
utilization. To address this mismatch, we redesign VSA execution
around the NPU's matrix and memory architecture, grouping
selected KV blocks and packing valid boundary tokens into tiles
suited to the Cube units, improving hardware utilization
while preserving VSA's attention mechanism.


Moreover, to further accelerate generation, we draw inspiration
from coarse-to-fine approaches that modify the generation
process~\citep{ho2022cascaded,podell2024sdxl,jin2024pyramidal}.
Although MiniMax-H3~\cite{minimax2026h3} supports low-resolution
generation, the resulting draft may contain compositional errors
that refinement cannot fully correct. In
Fig.~\ref{fig:Motivation}(a), for example, the draft contains an
incomplete human head, which remains incomplete after refinement
(Fig.~\ref{fig:Motivation}(b)). The full-resolution result
instead shows a complete human figure
(Fig.~\ref{fig:Motivation}(c)). This motivates us to improve the
coarse draft before refinement.

Supervising a low-resolution student with a full-resolution
teacher is challenging because their predictions cannot be
directly aligned across spatial resolutions. To bridge this gap,
we introduce Cross-Resolution Distribution Matching Distillation
(CR-DMD), which uses a frozen latent upsampler to map the
student's output to the teacher's native resolution. However,
supervision through the upsampled output may not sufficiently
constrain the low-resolution draft, leaving imperfections such
as overly smooth textures and grid artifacts. We therefore
introduce adversarial regularization directly in the
low-resolution latent space, where a discriminator distinguishes
generated latents from real video latents.

Even with a coherent draft, refinement may alter the established
scene. In Fig.~\ref{fig:Motivation}(d), the low-resolution draft
correctly depicts a dog and a frisbee, but the refiner turns the
frisbee into a hat on the dog (Fig.~\ref{fig:Motivation}(e)).
The full-resolution result retains the intended composition
(Fig.~\ref{fig:Motivation}(f)). To better preserve the draft, we
blend the refiner's estimated clean latent with the coarse
reference during sampling. This fusion admits a geometric
interpretation through the control point of a B\'ezier
curve~\cite{bezier1972numerical}; we call the resulting strategy
B\'ezier-Inspired Refinement (BIR). It encourages the refiner to
retain the draft's composition and objects while adding
fine-grained details.

For multi-device inference, we combine tensor-parallel attention
with sequence-parallel FFNs, selecting where to communicate
around the QKV projection based on the number of devices to
minimize inter-device data transfer.

We conduct extensive experiments against MiniMax-H3
~\cite{minimax2026h3} and representative acceleration methods,
including RainFusion~\cite{chen2025rainfusion2},
VSA~\cite{zhang2025vsa}, VEDA~\cite{han2026veda}, and
Sol-H3~\cite{li2026solh3}. As shown in Fig.~\ref{fig:teaser},
Ascend-H3 generates videos with strong semantic coherence and
fine-grained visual details, outperforming the acceleration
baselines in generation quality. On a single Ascend 910B NPU,
it achieves $24.7\times$ and $66.3\times$ speedups over
MiniMax-H3~\cite{minimax2026h3}  for 124- and 345-frame videos, respectively.

Our contributions are summarized as follows:
\begin{itemize}
\item Conceptually, we delve into the full-stack acceleration and
propose a framework tailored to MiniMax-H3 on Ascend NPUs.

\item Technically, we develop NPU-efficient VSA and multi-device
communication, and improve coarse-to-fine generation through
cross-resolution distribution matching distillation and B\'ezier-inspired refinement.
    
\item Experimentally, we conduct extensive experiments to
demonstrate that our framework outperforms recent state-of-the-art baselines
methods in both video generation quality and efficiency.
\end{itemize}

\vspace{-0.2cm}
\section{Methods}

\begin{figure}[t]
    \centering
    \includegraphics[width=0.83\linewidth]{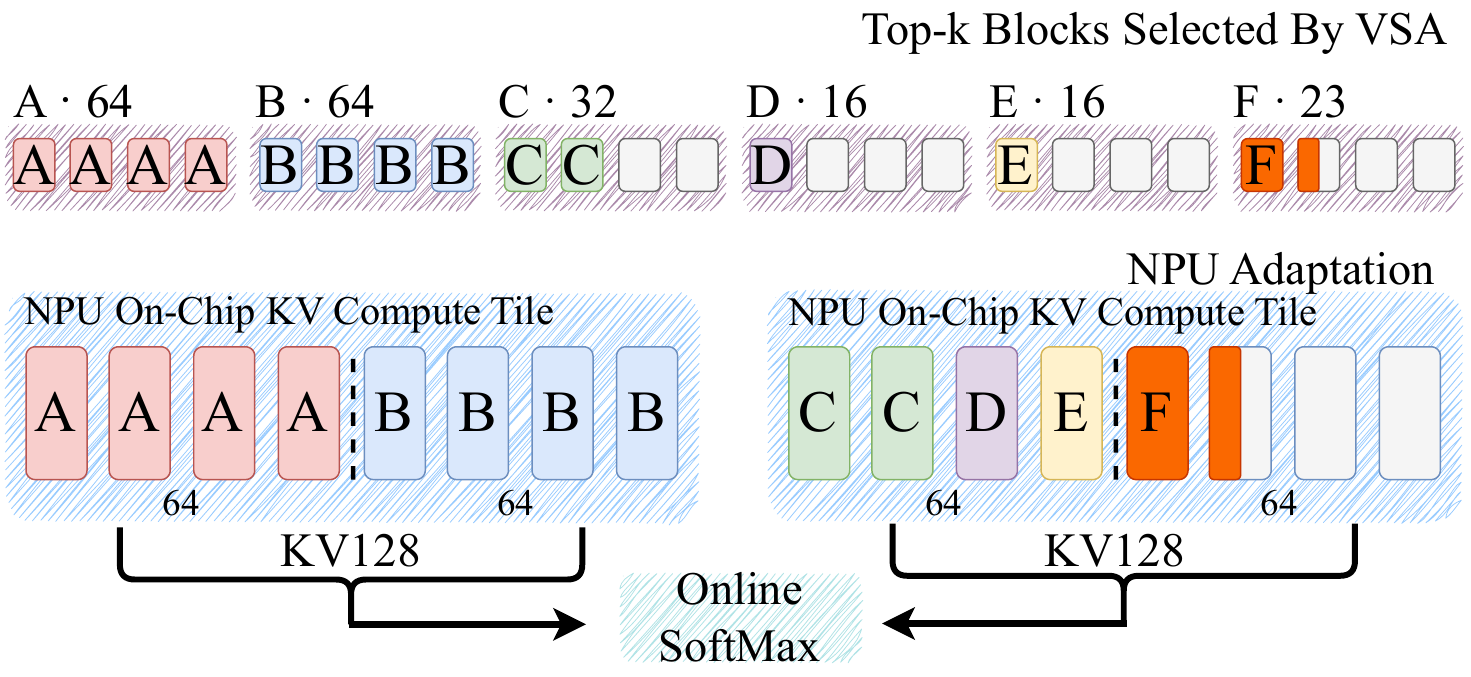}
    \vspace{-0.2cm}
    \caption{Overview of our NPU-efficient VSA implementation.}
    \label{fig:vsa_npu}
    \vspace{-0.4cm}
\end{figure}

\vspace{-0.1cm}

\subsection{NPU-Efficient VSA Execution}
\label{sec:npu_vsa}

We develop an NPU-efficient implementation of
VSA~\cite{zhang2025vsa} for the coarse stage. Our implementation
preserves VSA's original routing and gated coarse branch while
optimizing sparse attention execution.

\vspace{-0.3cm}
\paragraph{Custom Ascend C Kernel with Joint KV Execution.}
VSA selects KV blocks at a granularity of 64 tokens
~\cite{zhang2025vsa}, whereas the existing Ascend block-sparse
attention backend uses a default KV block size of 128
~\cite{ascend_ops_transformer}. In the default path, each
selected KV64 block is duplicated to fill a KV128 tile,
introducing redundant data copying and computation.

We implement a custom Ascend C kernel that accesses the
KV64 blocks selected by VSA's Top-$k$ routing. For each query
block, it packs two selected KV64 blocks into adjacent
positions in on-chip memory and processes them as a KV128
tile. The selected blocks need not be adjacent in the original
sequence. This improves tile utilization while preserving the
original routing decisions.

We further process multiple selected blocks before updating
the online-softmax state, reducing the frequency of reductions
and state updates while maintaining a common normalization
over all valid selected tokens (Fig.~\ref{fig:vsa_npu} (left)). In the respective
ablations, multi-block softmax processing reduces latency by
25.97\%, and KV64-to-KV128 packing reduces it by 4.15\%.
\vspace{-0.5cm}

\paragraph{Boundary-Aware KV Packing.}
VSA~\cite{zhang2025vsa} partitions video tokens into fixed-size
3D cubes. When the spatiotemporal dimensions are not divisible
by the cube dimensions, boundary padding introduces invalid
tokens and extra data movement.

To reduce this overhead while retaining KV64 routing, we pair
complete KV64 blocks and group valid tokens from incomplete
blocks into 16-token pages. These pages are packed into KV128
computation tiles, with invalid positions masked during attention
(Fig.~\ref{fig:vsa_npu} (right). The tiles are assembled using
indices derived directly from the Top-$k$ routing results, with
contiguous transfers merged to avoid mask scanning. In our
ablations, boundary compaction with direct indexing and fused
data movement reduces latency by 7.55\%, while prioritizing
complete KV64 blocks yields a further 2.59\% reduction.

\begin{figure*}[t]
    \centering
    \includegraphics[width=\textwidth]{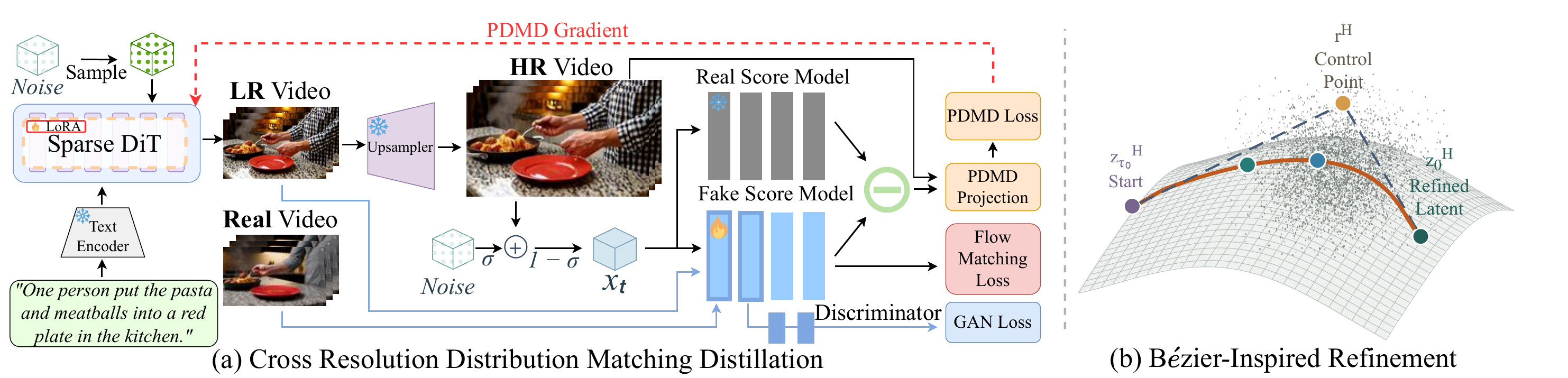}
    \caption{
    Overview of our coarse-to-fine framework.
    (a) Cross-resolution distillation maps the coarse generator's
    output to high resolution for PDMD supervision, while adversarial
    regularization directly improves the low-resolution draft.
    (b) B\'ezier-inspired refinement uses the mapped coarse draft
    as a control point, guiding high-resolution detail
    generation while encouraging preservation of the coarse
    composition.
    }
    \vspace{-0.2cm}
    \label{fig:methods}

\vspace{-0.3cm}
\end{figure*}

\vspace{-0.1cm}






\subsection{Coarse-to-Fine Generation}
\label{sec:coarse_to_fine}

We generate videos with a coarse-to-fine pipeline: a
low-resolution H3 generator establishes the scene composition
and motion, and a high-resolution refiner enhances the draft.
The stages are connected in latent space by mapping and
upsampling the coarse latent to the refiner's space.

We improve draft quality through Cross-Resolution Distribution
Matching Distillation (CR-DMD) and introduce B\'ezier-Inspired
Refinement (BIR) to enhance details while preserving the draft's
composition.

\vspace{-0.4cm}

\paragraph{Cross-Resolution Distribution Matching Distillation.}
\label{sec:cross_res dist}

In our coarse-to-fine pipeline, the low-resolution draft
establishes the scene layout and motion, making its quality
essential to the final video. Supervising the coarse generator
with a full-resolution teacher requires bridging the spatial
mismatch between their latent predictions. Prior work
~\cite{chen2026rmd} explored the distillation of multi-resolution cascaded generator. We instead
focus on improving the coarse generator at a fixed low
resolution. Starting from a few-step student, we adapt it using
projected distribution matching distillation
(PDMD)~\cite{wang2026pdmdprojecteddistributionmatching}.

To align the student output with the teacher's native resolution,
we use a frozen, differentiable LBH upscaler
$U$~\cite{lbh2026minimaxupscaler}. It maps the student's clean
latent prediction $\widehat{x}_{\theta}^{L}$ to
$y_{\theta}^{H}=U(\widehat{x}_{\theta}^{L})$. The upsampled latent is then noised at high resolution and
evaluated by both the teacher and fake-score model. Following
PDMD, their endpoint predictions define a normalized projected
update $u_{\mathrm P}$, which removes the component aligned with
the student--fake-score residual.

We optimize the student with
\begin{equation}
\mathcal{L}_{\mathrm{CR}}
=
\operatorname{MSE}\!\left(
y_{\theta}^{H},
\operatorname{sg}(y_{\theta}^{H}-u_{\mathrm P})
\right),
\label{eq:crd_matching}
\end{equation}
where $\operatorname{sg}$ denotes stop-gradient. Gradients pass
through the frozen upscaler to supervise the low-resolution
student.

However, supervision through the upsampled output may leave
artifacts such as grid patterns in the coarse draft, affecting
subsequent refinement. Motivated by DMD2
~\cite{yin2024improveddistributionmatchingdistillation}, we apply a GAN loss directly in the
low-resolution latent space to address artifacts in the coarse
draft. This provides direct supervision to the student and
encourages more realistic outputs, as shown in
Fig.~\ref{fig:methods}(a).

The discriminator $D$ uses the fake-score backbone to extract
features and a trainable classification head to distinguish
real from generated video latents. Let $x$ and
$\hat{x}=\widehat{x}_{\theta}^{L}$ denote real and generated
low-resolution latents, respectively, and let $c$ be their text
condition. We train $D$ with
\begin{equation}
\begin{aligned}
\mathcal{L}_{D}
=
-\mathbb{E}\big[
&\log D(x,c) \\
&+ \log\left(1-D(\operatorname{sg}(\hat{x}),c)\right)
\big].
\end{aligned}
\label{eq:crd_discriminator}
\end{equation}
The student is trained to produce realistic outputs:
\begin{equation}
\mathcal{L}_{G}
=
-\mathbb{E}\left[\log D(\hat{x},c)\right].
\label{eq:crd_generator}
\end{equation}
Its overall objective is
\begin{equation}
\mathcal{L}_{\mathrm{student}}
=
\mathcal{L}_{\mathrm{PDMD}}
+
\lambda_{\mathrm G}\mathcal{L}_{G},
\label{eq:crd_total}
\end{equation}
where $\mathcal{L}_{\mathrm{PDMD}}$ is the weighted sum of
cross-resolution video PDMD and audio PDMD in its native latent
space. The adversarial loss is applied only to video.

\vspace{-0.3cm}

\paragraph{B\'ezier-Inspired Refinement.}
\label{sec:fine_refinement}
The coarse generator produces a low-resolution draft that
establishes the scene layout and motion. To preserve these
properties during refinement, a mapper and an upsampler align
the coarse latent with the refiner's latent space and target
resolution, producing a clean reference $r^H$ and a mapped
noisy latent $z_t^H$. The latter initializes the high-resolution
refiner.

During refinement, we estimate the clean high-resolution latent
from the refiner's velocity prediction and fuse it with the
coarse reference:
\begin{equation}
\begin{aligned}
    \widehat{z}_0^H
    &= z_t^H-t\,v_{\phi}(z_t^H,t),
    \qquad
    \widetilde{z}_0^H
    &= (1-\lambda)\widehat{z}_0^H+\lambda r^H.
\end{aligned}
\label{eq:fine_latent_fusion}
\end{equation}
Here, $v_{\phi}(z_t^H,t)$ is the velocity prediction for the
current noisy latent $z_t^H$, and $\lambda$ controls the
reference's contribution to the fused latent.
To provide a geometric interpretation of refinement, we consider
a quadratic B\'ezier curve, as illustrated in
Fig.~\ref{fig:methods}(b). We use the mapped high-resolution
noisy latent $z_t^H$ from Stage 1 as the starting point, the
final refined latent $z_0^H$ from Stage 2 as the endpoint, and
the clean reference $r^H$ as the control point:
\begin{equation}
    z_s^{H,B}
    =
    (1-s)^2 z_t^H
    +2s(1-s)r^H
    +s^2 z_0^H,
    \label{eq:fine_bezier}
\end{equation}
where $s\in[0,1]$ is the B\'ezier curve parameter. The curve
starts from $z_t^H$ at $s=0$ and reaches $z_0^H$ at $s=1$,
while $r^H$ shapes the path between them.

\begin{figure}[t]
    \centering
    \includegraphics[width=0.68\linewidth,height=3.3cm]{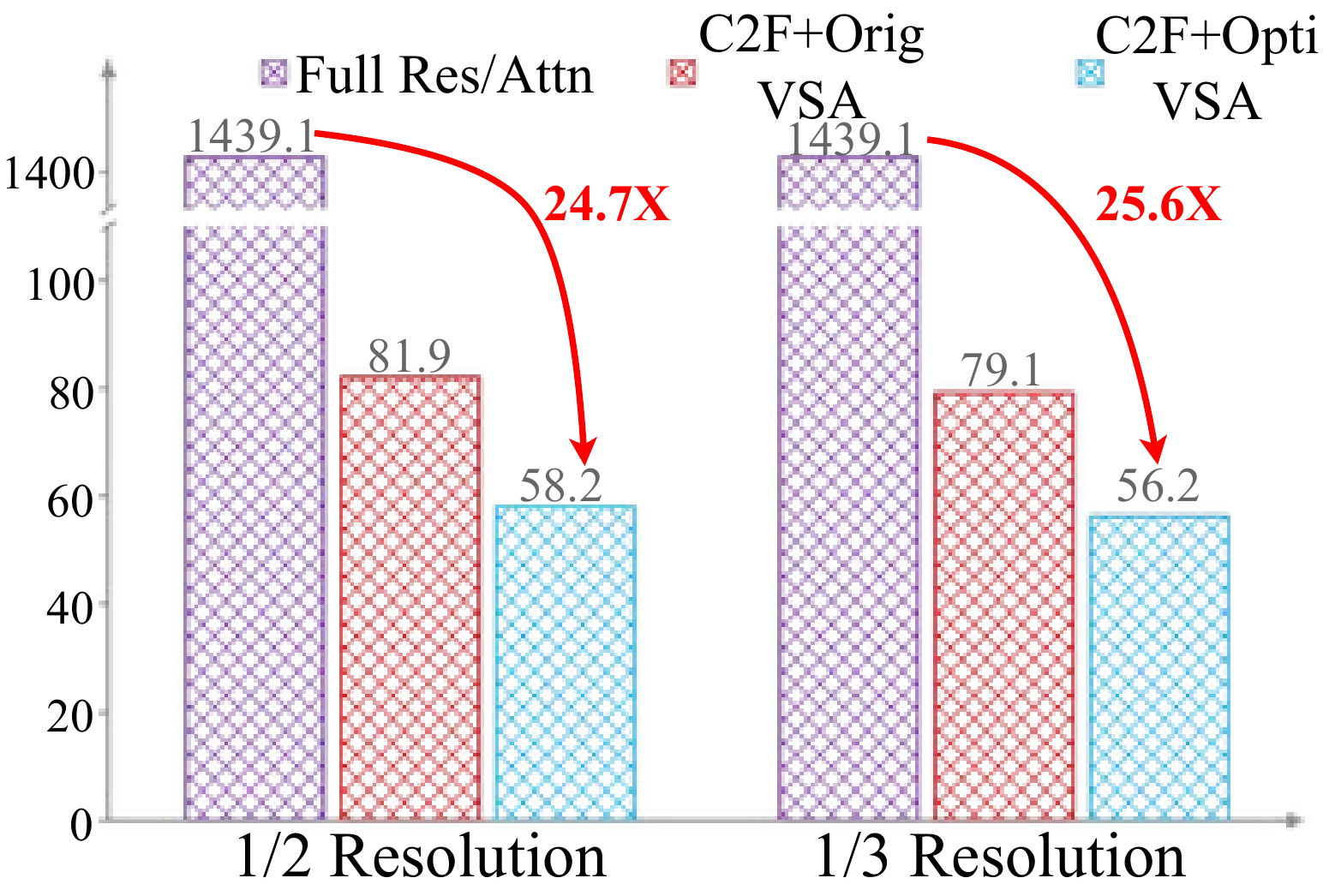}
    \vspace{-0.2cm}
    \caption{
    Contribution of each component to end-to-end speedup
    on a single Ascend 910B, using 124-frame videos at $1344\times768$.
    }
    \label{fig:Speedup}
    \vspace{-0.5cm}
\end{figure}

Differentiating Eq.~\eqref{eq:fine_bezier} and defining
$\alpha_s=1-s$ and $\kappa_s=2/s$ gives
\begin{equation}
    \frac{dz_s^{H,B}}{ds}
    =
    \kappa_s
    \left[
    z_s^{H,B}
    -
    \left(
    \alpha_s z_t^H
    +(1-\alpha_s)r^H
    \right)
    \right],
    \quad s>0.
    \label{eq:fine_bezier_velocity}
\end{equation}
The tangent therefore depends on the current curve state and a
weighted combination of the initial noisy latent and the
reference. While Eq.~\eqref{eq:fine_latent_fusion} specifies
reference-guided fusion in the clean latent space,
Eqs.~\eqref{eq:fine_bezier} and
\eqref{eq:fine_bezier_velocity} provide a global geometric
interpretation of how the coarse reference guides refinement
toward the final high-resolution output. Their efficiency contribution to
speedup is shown in Fig.~\ref{fig:Speedup}.

\vspace{-0.1cm}
\subsection{Communication-Aware Hybrid Parallelism}
\label{sec:parallel_inference}


For multi-device inference, we adopt a hybrid parallelization
strategy to minimize inter-device data transfer. Input tokens
are distributed across devices, with attention computation
partitioned across heads and FFN and residual operations
performed locally on each token partition.

\vspace{-0.35cm}

\paragraph{Attention Parallelism.}
Let $N$ denote the global token count, $d$ the hidden dimension,
$a$ the total attention-head width, and $P$ the number of
devices. We consider two communication placements.

In the \textit{pre-projection} path, each device normalizes and
adaptively modulates its local tokens before All-Gathering the
hidden states. It then projects the full sequence into QKV and
VSA compression-gate features for its assigned heads. After
attention, the output projection produces partial hidden states,
which are summed and partitioned across tokens by Reduce-Scatter.

In the \textit{post-projection} path, each device projects its
local tokens into QKV and VSA compression-gate features for all
heads. All-to-All redistributes these features across heads.
After attention, an inverse All-to-All restores the
token-partitioned layout before the output projection.

Let $b$ denote the bytes per communicated element.
Assuming uniform partitioning and bandwidth-optimal
collectives, and ignoring padding and protocol overhead,
the ideal per-device send volumes across both sides of
attention are
\begin{equation}
\begin{gathered}
\begin{aligned}
C_{\mathrm{pre}}
&= b\,\frac{P-1}{P}\,N(d+d)
 = b\,\frac{P-1}{P}\,2Nd, \\
C_{\mathrm{post}}
&= b\,\frac{P-1}{P^{2}}\,N(4a+a)
 = b\,\frac{P-1}{P^{2}}\,5Na,
\end{aligned}
\\[4pt]
\frac{C_{\mathrm{post}}}{C_{\mathrm{pre}}}
= \frac{5a}{2Pd}.
\end{gathered}
\label{eq:attention_comm_cost}
\end{equation}
The two $d$ terms represent the input All-Gather and output
Reduce-Scatter. The $4a$ term represents Q, K, V, and the VSA
compression gate, while the remaining $a$ represents the
inverse exchange of attention outputs.

\begin{figure}[t]
    \centering
    \includegraphics[width=0.82\linewidth]{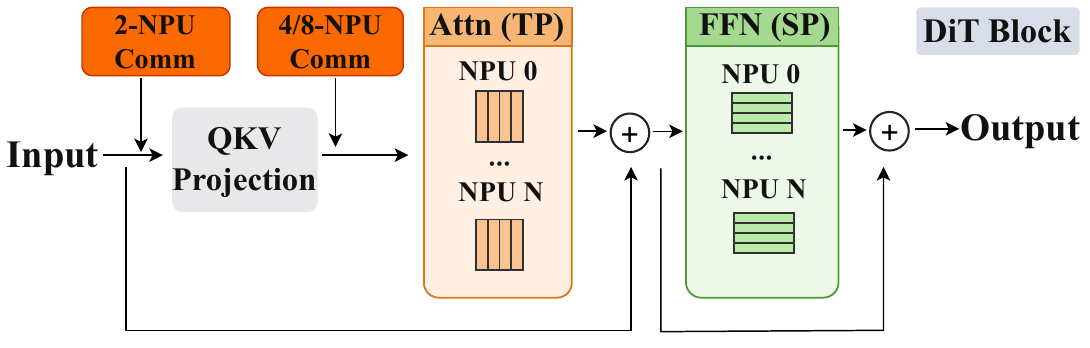}
    \vspace{-0.2cm}
    \caption{Multi-device inference with pre-QKV communication on 2 NPUs and post-QKV communication on 4/8 NPUs.}
    \label{fig:parallel_comparison}
\vspace{-0.4cm}
\end{figure}

Pre-projection communicates hidden states, while post-projection
exchanges wider attention features partitioned across heads.
Their relative communication volume therefore depends on the
feature widths and device count. For MiniMax-H3
~\cite{minimax2026h3}, $a/d=4/3$ gives
$C_{\mathrm{post}}/C_{\mathrm{pre}}=10/(3P)$ from
Eq.~\eqref{eq:attention_comm_cost}, favoring pre-projection
communication on 2 NPUs and post-projection communication on
4 and 8 NPUs. In our measurements,
pre-projection reduces end-to-end latency by 4.5\% on 2 NPUs,
while post-projection reduces it by 1.0\% and 9.7\% on 4 and
8 NPUs, respectively. Both placements outperform default TP,
informing our choice in Fig.~\ref{fig:parallel_comparison}.

\vspace{-0.4cm}

\paragraph{FFN and Residual Parallelism.}
Each device retains its local input tokens for the attention
residual connection. After attention-output redistribution,
the gated residual update is performed locally. FFN weights
are replicated, and each device applies the FFN to its own
token partition without cross-device communication within
the FFN. The second gated residual update is also local.

\begin{table*}[t]
\centering
\footnotesize
\setlength{\tabcolsep}{4pt}
\renewcommand{\arraystretch}{1.2}

\resizebox{\textwidth}{!}{%
\begin{tabular}{c|l|cccccc|c|c|c}
\toprule
\makecell[c]{\textbf{Video}\\\textbf{Length}} &
\makecell[c]{\textbf{Models}} &
\makecell[c]{\textbf{Subject}\\\textbf{Consistency}} &
\makecell[c]{\textbf{Background}\\\textbf{Consistency}} &
\makecell[c]{\textbf{Motion}\\\textbf{Smoothness}} &
\makecell[c]{\textbf{Aesthetic}\\\textbf{Quality}} &
\makecell[c]{\textbf{Imaging}\\\textbf{Quality}} &
\makecell[c]{\textbf{Overall}\\\textbf{Consistency}} &
\makecell[c]{\textbf{Overall}\\\textbf{Score}} &
\makecell[c]{\textbf{GPU}\\\textbf{Time} (s)} &
\makecell[c]{\textbf{NPU}\\\textbf{Time} (s)} \\
\midrule

\multirow{6}{*}{\makecell[c]{124\\Frames}}
& MiniMax-H3~\cite{minimax2026h3}
    & \underline{93.4\%} & \textbf{94.0\%} & \textbf{99.1\%}
    & \underline{66.0\%} & 69.6\% & 27.9\%
    & \underline{75.0\%}
    & 948.20 & 1439.00 \\
& RainFusion~\cite{chen2025rainfusion2}
    & \textbf{93.5\%} & 93.7\% & \textbf{99.1\%}
    & 65.3\% & 68.1\% & 26.7\% & 74.4\%
    & -- & $1093.98^{\textcolor{green!65!black}{1.3\times}}$ \\
& VSA~\cite{zhang2025vsa}
    & 93.2\% & 93.0\% & 98.8\%
    & 64.7\% & \underline{70.1\%} & \underline{28.9\%}
    & 74.8\%
    & $77.25^{\textcolor{green!65!black}{12.3\times}}$ & -- \\
& Veda~\cite{han2026veda}
    & \underline{93.4\%} & 93.1\% & 98.6\%
    & 65.9\% & 69.5\% & \textbf{29.1\%}
    & 74.9\%
    & $117.39^{\textcolor{green!65!black}{8.1\times}}$ & -- \\
& Sol-H3~\cite{li2026solh3}
    & 92.8\% & 93.2\% & 98.8\%
    & 64.4\% & 69.8\% & 28.4\% & 74.6\%
    & $64.23^{\textcolor{green!65!black}{14.8\times}}$ & -- \\
\cmidrule(l){2-11}
& Ours
    & \textbf{93.5\%} & \underline{93.8\%} & \underline{98.9\%}
    & \textbf{66.1\%} & \textbf{71.0\%} & 28.8\%
    & \textbf{75.4\%}
    & $63.87^{\textcolor{green!65!black}{14.8\times}}$
    & $58.2^{\textcolor{green!65!black}{24.7\times}}$ \\
\midrule

\multirow{6}{*}{\makecell[c]{345\\Frames}}
& MiniMax-H3~\cite{minimax2026h3}
    & 91.4\% & 89.6\% & \textbf{99.0\%}
    & 65.5\% & \textbf{70.8\%} & 29.0\% & 74.2\%
    & 4952.82 & 8685.86 \\
& RainFusion~\cite{chen2025rainfusion2}
    & 88.6\% & 89.6\% & \textbf{99.0\%}
    & 64.3\% & 69.7\% & \underline{29.4\%} & 73.4\%
    & -- & $5290.99^{\textcolor{green!65!black}{1.6\times}}$ \\
& VSA~\cite{zhang2025vsa}
    & 86.5\% & 86.8\% & 98.7\%
    & \underline{66.4\%} & 70.5\% & 29.0\% & 73.0\%
    & $229.41^{\textcolor{green!65!black}{21.6\times}}$ & -- \\
& Veda~\cite{han2026veda}
    & \underline{91.7\%} & \textbf{90.8\%} & 98.7\%
    & 66.2\% & 69.5\% & \textbf{29.7\%} & \underline{74.4\%}
    & $340.02^{\textcolor{green!65!black}{14.6\times}}$ & -- \\
& Sol-H3~\cite{li2026solh3}
    & 90.0\% & 88.0\% & \underline{98.9\%}
    & 64.3\% & 68.3\% & 29.2\% & 73.1\%
    & $103.82^{\textcolor{green!65!black}{47.7\times}}$ & -- \\
\cmidrule(l){2-11}
& Ours
    & \textbf{92.5\%} & \underline{90.0\%} & \underline{98.9\%}
    & \textbf{66.7\%} & \underline{70.6\%} & 29.1\%
    & \textbf{74.6\%}
    & $103.00^{\textcolor{green!65!black}{48.1\times}}$
    & $131.0^{\textcolor{green!65!black}{66.3\times}}$ \\
\bottomrule
\end{tabular}%
}
\vspace{-0.2cm}
\caption{
Quantitative comparison with MiniMax-H3~\cite{minimax2026h3}
and acceleration baselines on VBench~\cite{huang2024vbench}.
The overall score averages the six metrics. Best and second-best
scores are bold and underlined, respectively. Speedups are
relative to MiniMax-H3~\cite{minimax2026h3} on the same device.
}
\vspace{-0.4cm}
\label{tab:main_comparison}
\end{table*}

\vspace{-0.1cm}



\subsection{Deployment Toolkit}
\label{sec:model_compression}

We combine layer pruning, quantization, and precomputation of
timestep-dependent modulation to reduce the computational cost of
MiniMax-H3~\cite{minimax2026h3}. 

\vspace{-0.2cm}
\paragraph{Layer pruning.}
To reduce coarse-generation cost, we measure the L2 norm of each
transformer layer's residual update and prune layers with
relatively small updates, yielding a 40-layer student. We group
the retained layers into stages according to their original index
continuity and align the student's representation at each stage
endpoint with the corresponding reference. The alignment loss is
combined with the flow matching objective:
\begin{equation}
    \mathcal{L}
    =
    \mathcal{L}_{\mathrm{FM}}
    +
    \mathcal{L}_{\mathrm{align}}.
    \label{eq:pruning_training_loss}
\end{equation}
The student is then further trained with cross-resolution PDMD
and low-resolution adversarial regularization. In a structural
ablation on a single Ascend 910B3 NPU, pruning reduces denoising
time by 19.4\%.

\vspace{-0.3cm}
\paragraph{Precomputation of AdaLN projections.}
For frozen AdaLN projections and a fixed sampling schedule, we
precompute the modulation parameters for each layer and timestep:
\begin{equation}
    \mathbf c_{l,t}
    =
    W_l\,\operatorname{SiLU}(\mathbf e_t)+\mathbf b_l,
    \label{eq:adaln_precompute}
\end{equation}
where $\mathbf e_t$ is the timestep embedding. During inference,
we reuse the cached parameters and keep the AdaLN weights on the
CPU to reduce device memory. This precomputation reduces denoising
time by 35.4\% in our single-Ascend 910B3 NPU test.

\vspace{-0.3cm}
\paragraph{NPU quantization.}
We adopt vLLM-Omni's W8A8 quantization
~\cite{vllmomni2026technicalreport,yin2026vllmomni}, using
per-channel INT8 weights and dynamically quantized per-token
activations. Supported matrix multiplications use INT8 NPU
operators, while other operations retain their original precision.
Quantization reduces denoising time by 40.7\% in our
single-Ascend 910B3 NPU test.

\vspace{-0.1cm}

\section{Experiments}
\label{sec:experiments}

\vspace{-0.1cm}
\subsection{Settings and Implementation Details}
\label{sec:experiment_settings}

\paragraph{Training settings.}
We use the original MiniMax-H3~\cite{minimax2026h3} to
synthesize 5,000 training videos at $1344\times768$ resolution,
including 124-frame, 5-second videos and 345-frame, 14-second
videos. At one-third resolution, dense attention has the lowest
latency among the evaluated implementations. We train a LoRA
adapter with flow matching (FM) for 20,000 steps, then construct
a 40-layer student through pruning and 2,000 steps of stage-wise
alignment (Sec.~\ref{sec:model_compression}). The student is
further trained with PDMD+GAN for 200 steps for mobile deployment. At half resolution, optimized VSA achieves the lowest latency.
We train a LoRA adapter with dense attention and FM for 6,000
steps, then continue training it with PDMD+GAN for 50 steps. The
student is initialized with FastH3~\cite{zhang2025vsa}, whose
LoRA and gate parameters remain frozen. All training uses AdamW
with a global batch size of 8 on eight Ascend 910B3 NPUs.

\vspace{-0.1cm}

\subsection{Main Comparisons}
\label{sec:main_comparisons}

\begin{figure*}[t]
    \centering
    \includegraphics[width=0.85\textwidth]{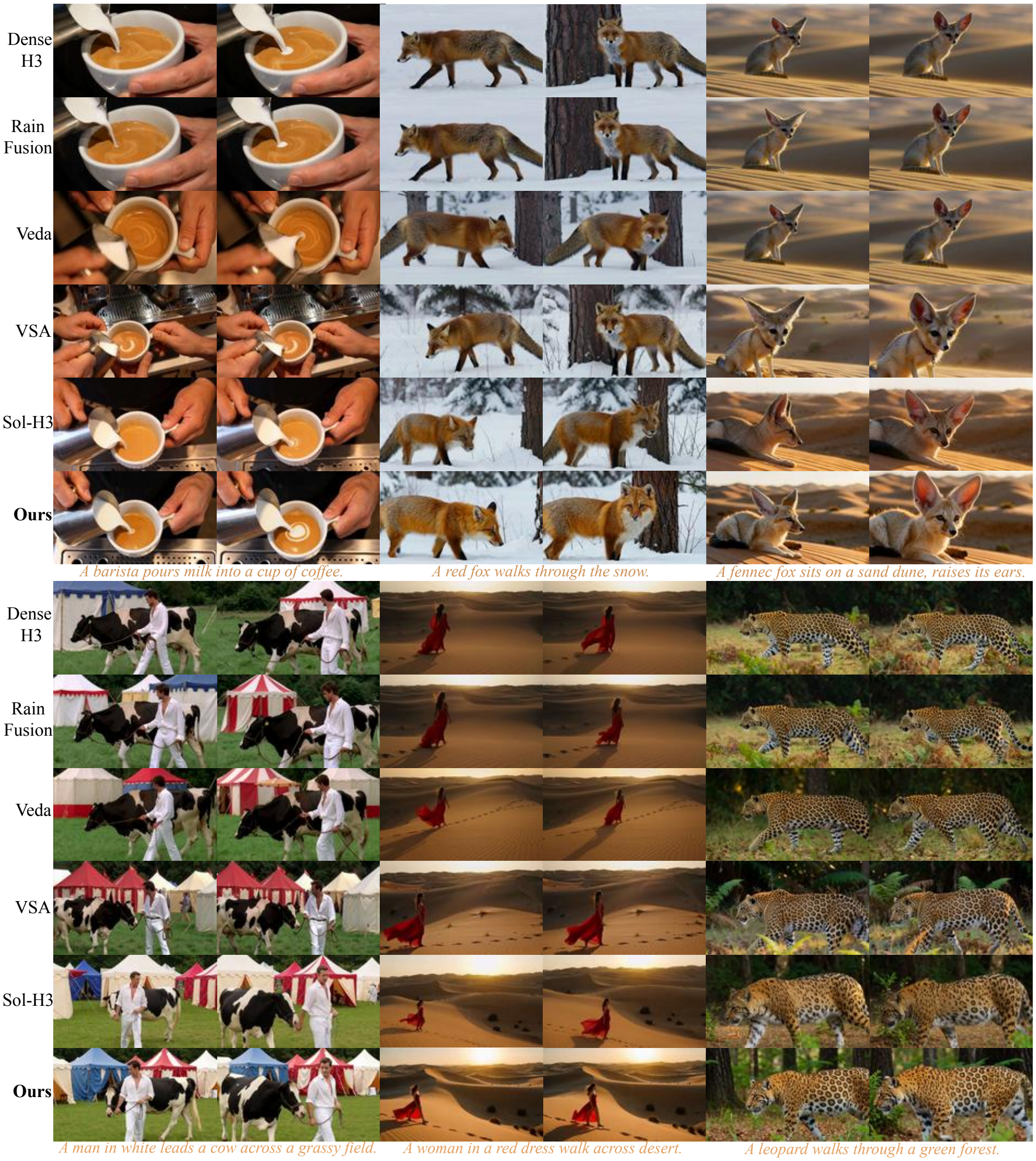}
\vspace{-0.3cm}
    \caption{
    Qualitative comparison of videos generated by different methods based on
    MiniMax-H3~\cite{minimax2026h3}. Our \textbf{Ascend-H3} generates videos with consistent
    content and smooth motion while preserving fine-grained
    visual details, resulting in improved aesthetic quality.
    }
\vspace{-0.1cm}
    \label{fig:Qualitative}
\end{figure*}


\begin{table*}[t]
\centering
\footnotesize
\setlength{\tabcolsep}{4pt}
\renewcommand{\arraystretch}{1.2}

\resizebox{0.85\textwidth}{!}{%
\begin{tabular}{c|c|cccccc|c}
\toprule
\textbf{Stage} &
\textbf{Variants} &
\makecell[c]{\textbf{Subject}\\\textbf{Consistency}} &
\makecell[c]{\textbf{Background}\\\textbf{Consistency}} &
\makecell[c]{\textbf{Motion}\\\textbf{Smoothness}} &
\makecell[c]{\textbf{Aesthetic}\\\textbf{Quality}} &
\makecell[c]{\textbf{Imaging}\\\textbf{Quality}} &
\makecell[c]{\textbf{Overall}\\\textbf{Consistency}} &
\makecell[c]{\textbf{Overall}\\\textbf{Score}} \\
\midrule
\multirow{3}{*}{\makecell[c]{Coarse\\stage}}
& \textit{w/} Direct-DMD
    & 90.4\% & 89.6\% & 98.0\%
    & \textbf{63.6\%} & 70.0\% & 29.0\%
    & 73.4\% \\
& \textit{w/} Up-DMD
    & \textbf{93.0\%} & \underline{91.8\%} & \underline{98.6\%}
    & 62.5\% & \underline{70.0\%} & \textbf{29.5\%}
    & \underline{74.2\%} \\
& \textit{w/} CR-DMD
    & \underline{92.9\%} & \textbf{92.4\%} & \textbf{98.7\%}
    & \underline{63.5\%} & \textbf{70.6\%} & \underline{29.3\%}
    & \textbf{74.6\%} \\
\midrule
\multirow{3}{*}{\makecell[c]{Fine\\stage}}
& \textit{w/} C2F
    & 92.8\% & 93.4\% & \underline{98.8\%}
    & \underline{65.4\%} & \textbf{71.1\%} & 28.7\%
    & \underline{75.0\%} \\
& Ours ($\lambda = 0.4$)
    & \textbf{93.5\%} & \underline{93.8\%} & \textbf{98.9\%}
    & \textbf{66.1\%} & \underline{71.0\%} & \underline{28.8\%}
    & \textbf{75.4\%} \\
& Ours ($\lambda = 0.7$)
    & \underline{93.3\%} & \textbf{93.9\%} & \textbf{98.9\%}
    & 64.5\% & 70.5\% & \textbf{29.3\%}
    & 75.1\% \\
\bottomrule
\end{tabular}%
}
\vspace{-0.2cm}
\caption{
Quantitative ablation results. The best and second-best scores are highlighted in bold and underlined, respectively, with rankings computed separately within the Coarse and Fine groups.
}
\vspace{-0.3cm}
\label{tab:ablations}
\end{table*}

\vspace{-0.1cm}

We compare our method with four groups of approaches: (1) the
original MiniMax-H3~\cite{minimax2026h3}; (2) RainFusion
~\cite{chen2025rainfusion2}, an NPU-oriented acceleration
method; (3) GPU-oriented sparse attention methods, including
VSA (FastH3)~\cite{zhang2025vsa} and Veda (Miowtion)
~\cite{han2026veda}; and (4) Sol-H3~\cite{li2026solh3},
which also uses a coarse-to-fine pipeline. For VSA, Veda, and
Sol-H3, we evaluate their fastest few-step configurations.
For a fair comparison with Sol-H3, we use the same
half-resolution setting for coarse generation.

We evaluate videos at a resolution of $1344 \times 768$ and two
lengths of 124 and 345 frames, using six VBench~\cite{huang2024vbench}
metrics: Subject Consistency, Background Consistency, Motion
Smoothness, Aesthetic Quality, Imaging Quality, and Overall
Consistency. For each metric, we sample 70 prompts and generate
five videos per prompt using different random seeds, resulting in
350 videos per metric for each video length.


\vspace{-0.2cm}

\paragraph{Quantitative Results.}

As shown in Table~\ref{tab:main_comparison}, our method achieves
quality comparable to MiniMax-H3~\cite{minimax2026h3} on both
124- and 345-frame videos, while obtaining higher overall scores
than Sol-H3~\cite{li2026solh3}, VSA~\cite{zhang2025vsa},
Veda~\cite{han2026veda}, and
RainFusion~\cite{chen2025rainfusion2}. Our methods performs particularly
well in subject consistency, aesthetic quality, and imaging
quality, reflecting stable subject appearance, coherent
composition, and rich visual details. It also remains competitive
on the other metrics. We use $\lambda=0.4$ for stable generation;
the effect of this weight is discussed in
Sec.~\ref{sec:bezier_ablation}.

\vspace{-0.3cm}

\paragraph{Qualitative Results.}

To visually assess generation quality, we compare our method
with MiniMax-H3~\cite{minimax2026h3} and the acceleration
baselines RainFusion~\cite{chen2025rainfusion2},
VSA~\cite{zhang2025vsa}, Veda~\cite{han2026veda}, and
Sol-H3~\cite{li2026solh3} under the same prompts. As shown in
Fig.~\ref{fig:Qualitative}, our method achieves visual quality
comparable to MiniMax-H3, with more consistent results and richer
details than VSA, Veda, and Sol-H3.

In the latte art example, VSA and Veda generate extra hands,
while our result remains coherent. In the cow-leading example,
Sol-H3 confuses the rope with the man's clothing, whereas our
method represents them more clearly. Our method also maintains
clear subjects and smooth motion in dynamic scenes, such as the
red fox in the snow and the woman with flowing hair. Vivid
colors and fine details are visible in the snowy branches,
desert vegetation, close-up fennec fox, and leopard in the
jungle.

\vspace{-0.3cm}
\paragraph{Efficiency Analysis.}
Table~\ref{tab:main_comparison} reports single-device end-to-end
inference latency at $1344 \times 768$ resolution for 124- and
345-frame videos. We evaluate RainFusion
~\cite{chen2025rainfusion2} on an Ascend 910B NPU, GPU-oriented
baselines on an NVIDIA A100 GPU, and our method on both. Speedups
are measured relative to MiniMax-H3~\cite{minimax2026h3}.

Our method achieves the fastest inference on both devices, with
$\mathbf{24.7\times}$ and $\mathbf{66.3\times}$ speedups on the
NPU and $\mathbf{14.8\times}$ and $\mathbf{48.1\times}$ on the
GPU for the two video lengths, respectively. Comparison with
Sol-H3~\cite{li2026solh3} suggests that BIR adds negligible
latency.


\begin{figure*}[t]
    \centering
    \includegraphics[width=0.93\textwidth]{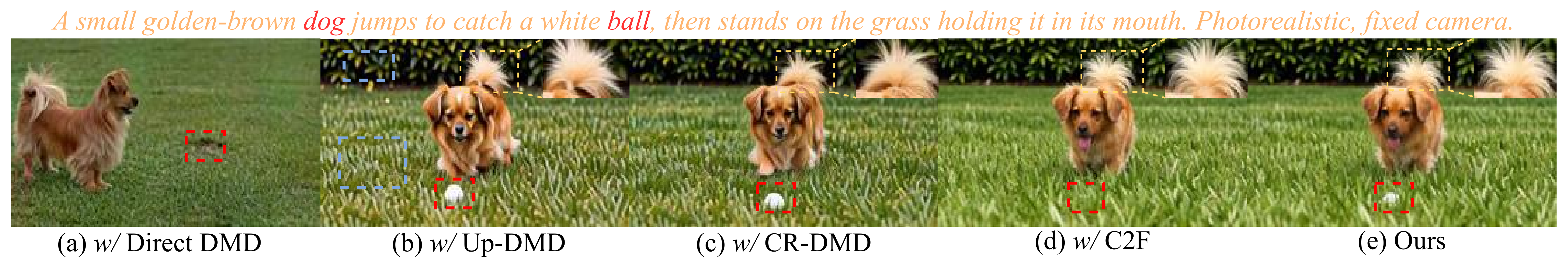}
    \vspace{-0.4cm}
    \caption{Qualitative ablations. We compare our method with alternative
variants under controlled settings. Red boxes highlight whether
the specified objects are generated correctly, while yellow boxes
show the corresponding enlarged details.}
    \label{fig:ablation}
\vspace{-0.4cm}
\end{figure*}

\vspace{-0.2cm}

\subsection{Ablation Study}

\vspace{-0.2cm}

\label{sec:ablation}
We conduct quantitative and qualitative ablation studies to
evaluate the contribution of each component: (i) Cross-Resolution
Distribution Matching Distillation (CR-DMD), (ii) Coarse-to-Fine
generation (C2F), and (iii) B\'ezier-inspired refinement (BIR).

\vspace{-0.4cm}

\paragraph{Cross-Resolution Distribution Matching Distillation
(CR-DMD).}
CR-DMD improves the quality of the coarse draft through
high-resolution supervision and adversarial regularization.
As shown in Fig.~\ref{fig:ablation}(a), distillation directly
from a low-resolution teacher (\textit{w/} Direct-DMD) produces
an overly simple composition and fails to generate the white
ball. Using an upsampler to enable high-resolution distillation
without GAN supervision (\textit{w/} Up-DMD) improves the
draft, but introduces glossy textures and visible artifacts
(Fig.~\ref{fig:ablation}(b)). By combining upsampler-assisted
distillation with GAN supervision, our (\textit{w/} CR-DMD) reduces excessive
saturation and produces finer details
(Fig.~\ref{fig:ablation}(c)), providing a more coherent draft
for subsequent refinement. It also
achieves the best overall balance of consistency and quality in
the coarse-stage quantitative results
(Table~\ref{tab:ablations}).

\vspace{-0.4cm}

\paragraph{Coarse-to-Fine Generation (C2F).}
High-resolution refinement enhances the low-resolution draft
(Fig.~\ref{fig:ablation}(c)), but without reference guidance
($\lambda=0$), it may alter the composition. For example, the
white ball specified in the prompt disappears after refinement
(Fig.~\ref{fig:ablation}(d), \textit{w/} C2F).

\begin{figure}[t]
    \centering
    \includegraphics[width=\linewidth]{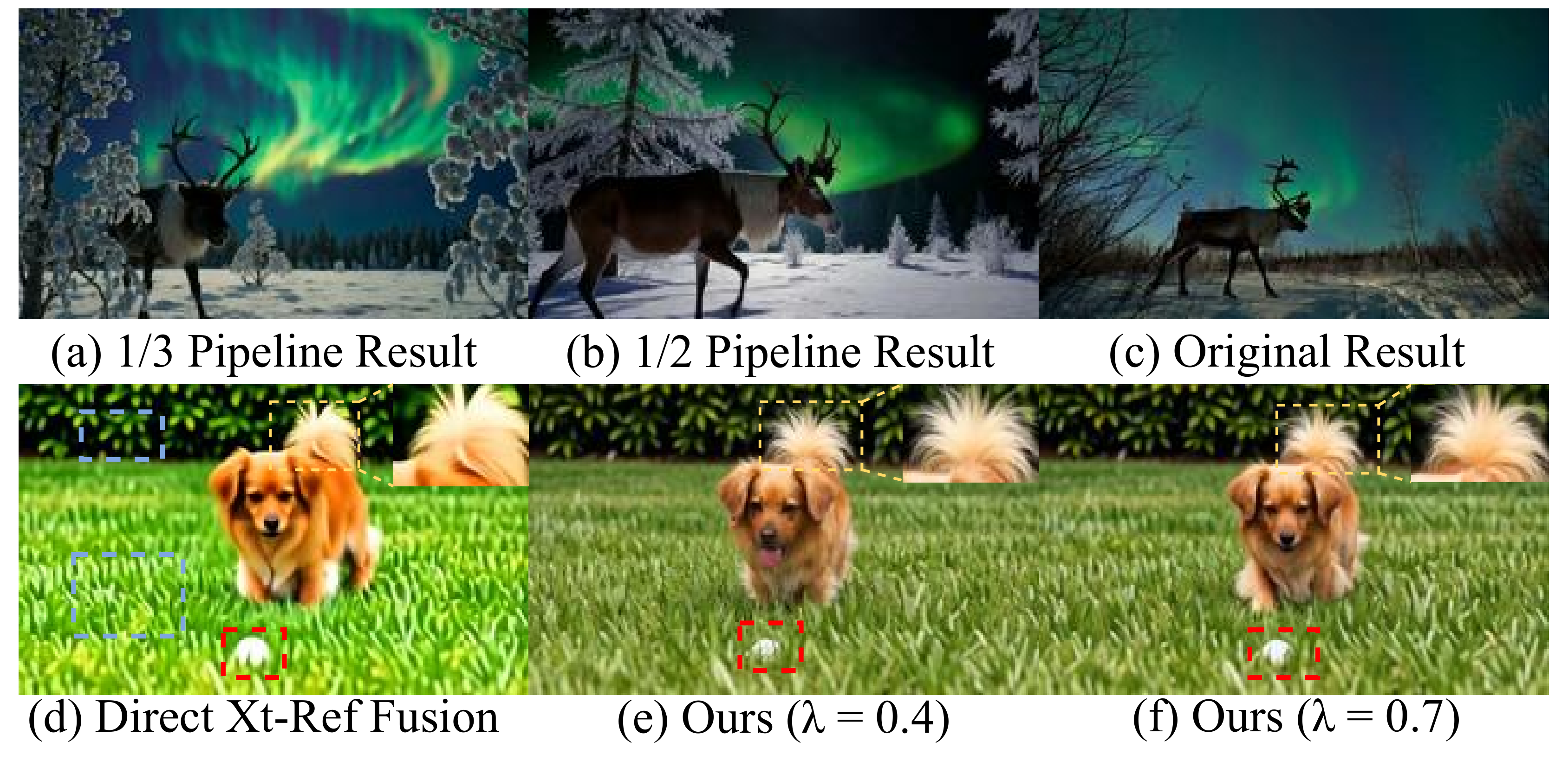}
    \vspace{-0.5cm}
    \caption{
    Results at one-third, half, and full resolution, and
    qualitative ablation of clean-latent estimation and
    reference $\lambda$ in BIR.
    }
    \label{fig:C2F X0}
    \vspace{-0.5cm}
\end{figure}

We also compare results generated from the same prompt using our one-third-resolution pipeline (Fig.~\ref{fig:C2F X0}(a)) 
on a Kirin 9000 chipset with layer pruning and quantization,
our half-resolution pipeline with multi-device inference and
quantization (Fig.~\ref{fig:C2F X0}(b)), and full-resolution Dense-H3 (Fig.~\ref{fig:C2F X0}(c)). All three produce
consistent, high-quality results. Details of the mobile
deployment are provided in the appendix.

\vspace{-0.2cm}

\paragraph{B\'ezier-Inspired Refinement (BIR).}
\label{sec:bezier_ablation}
BIR incorporates the coarse draft into refinement to better
preserve its composition. To minimize the overhead of
clean-latent estimation, fusion, and re-noising, we apply
guidance only once, after the first refinement step. With
$\lambda=0.4$, BIR retains both the dog and the ball while
producing details comparable to unguided refinement
(Fig.~\ref{fig:ablation}(d) and (e)). To assess the need for clean-latent estimation, we directly
fuse the noisy latent $x_t$ with the reference using the same
weight. This results in severe oversaturation compared with
fusion at the estimated clean endpoint
(Fig.~\ref{fig:C2F X0}(d) and (e)). Increasing the reference
weight to $\lambda=0.7$ further improves consistency with the
coarse draft, although some fine details become less pronounced
(Fig.~\ref{fig:C2F X0}(e) and (f)). We therefore recommend
$\lambda=0.4$ when prioritizing details and $\lambda=0.7$ when
structural preservation is more important.


\vspace{-0.2cm}
\paragraph{User Study.}

\label{sec:user_study}

\begin{figure}[t]
    \centering
    \includegraphics[width=\linewidth]{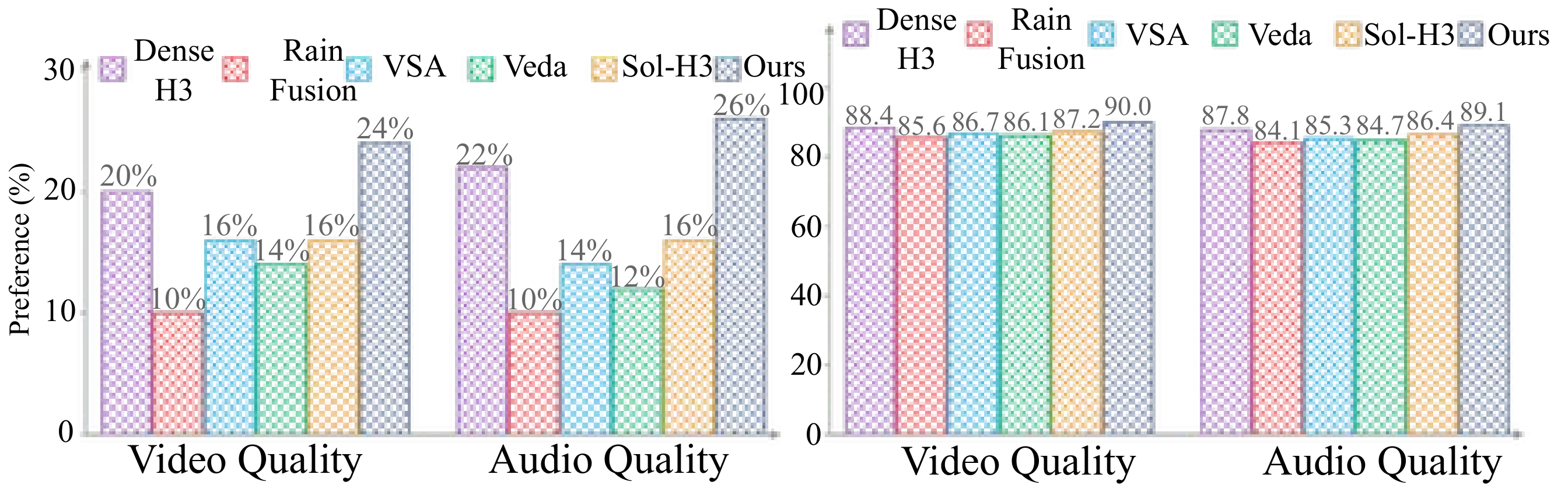}
    \vspace{-0.5cm}
    \caption{Human preferences and GPT scores.}
    \label{fig:user}
\vspace{-0.45cm}
\end{figure}

To further assess generation quality,
we conduct separate human and agent evaluations of six methods:
ours, MiniMax-H3~\cite{minimax2026h3}, VSA~\cite{zhang2025vsa},
Sol-H3~\cite{li2026solh3}, Veda~\cite{han2026veda}, and
RainFusion~\cite{chen2025rainfusion2}. We select 10 prompts from
VBench~\cite{huang2024vbench} and use two random seeds per prompt,
yielding 20 cases per method. For each case, 50 human participants view the videos in
randomized order and select their preferred result for Video Quality and Audio Quality. GPT-6.1 Terra
instead scores each method's results on the same criteria. As
shown in Fig.~\ref{fig:user}, our method receives the highest
human preference and agent scores across three criteria.

\vspace{-0.3cm}
\section{Conclusion}
\label{sec:con}

\vspace{-0.1cm}

We present Ascend-H3, a full-stack acceleration framework for
MiniMax-H3~\cite{minimax2026h3} on Ascend NPUs. By combining
NPU-efficient sparse attention and multi-device execution with
cross-resolution distillation and B\'ezier-inspired refinement,
Ascend-H3 accelerates video generation while preserving coherent
composition and fine-grained visual details. It also runs on a
Huawei smartphone NPU. 

\section*{LLM Usage Statement}

ChatGPT was used as an assistive tool to improve the language and
grammar of text drafted by the authors and to refine boilerplate code
for experimental pipelines and plots. The authors developed the
research questions, experimental designs, and theoretical derivations;
conducted the model training and evaluation; and obtained and verified
the numerical results and scientific conclusions. The authors take
full responsibility for the contents of this paper.

{
    \small

}
\maketitlesupplementary

\section{Related Work}
\label{sec:related}

\subsection{Video Diffusion Models}

Recent progress in video generation has been driven by large-scale
generative models, including the CogVideo
family~\cite{hong2022cogvideo,yang2025cogvideox},
HunyuanVideo~\cite{kong2024hunyuanvideo,wu2025hunyuanvideo15},
Wan~\cite{wan2025wan}, LongCat-Video~\cite{longcat2025},
SANA-Video~\cite{chen2025sanavideo},
Cosmos~3~\cite{nvidia2026cosmos3}, and
JoyAI-Echo~\cite{joy2026echo}.
Among them, MiniMax-H3~\cite{minimax2026h3} is a large-scale
model that jointly generates video and audio. Its multimodal
generation capability also requires acceleration methods to
consider audio alongside visual quality.

Generating high-resolution videos with these models remains
computationally demanding. Cascaded and multi-resolution
generation provide a widely used approach to reducing this
cost~\cite{ho2022cascaded,jin2025pyramidflow}: a low-resolution
stage first produces a coarse representation, which is then
refined at a higher resolution. For example, Sol-H3~\cite{li2026solh3} upsamples and maps
MiniMax-H3 latents to the LTX space for
refinement~\cite{lightricks2026ltx25}, which may alter the
coarse content and affect prompt alignment. Our framework instead emphasizes coarse-stage quality and uses a coarse-guided refinement strategy to enhance visual details
while preserving the draft's content and semantics.


\subsection{Distribution Matching Distillation}

Diffusion models require iterative denoising, making video generation computationally expensive.
Distillation reduces this cost by transferring pretrained
teachers to few-step students. Among these methods, distribution
matching aligns the student and teacher distributions without
requiring the student to reproduce the teacher's sampling
trajectory.

Distribution Matching Distillation (DMD)~\cite{yin2024onestep}
optimizes the student using the difference between teacher and
student score functions. DMD2~\cite{yin2024improved} improves
training stability by removing the regression loss and introducing
adversarial supervision. Projected Distribution Matching
Distillation (PDMD)~\cite{wang2026pdmdprojecteddistributionmatching}
further mitigates critic estimation errors through geometric
projection.

We extend distribution matching to a cross-resolution setting,
combining PDMD with adversarial supervision to train a few-step
coarse generator in Stage~1. This produces more coherent drafts for refinement in Stage~2.

\subsection{NPU-Efficient Video Generation}

Recent work has explored efficient video generation on Ascend
NPUs. MindIE-SD~\cite{mindiesd} provides an inference toolkit
with quantization and multi-device parallelism.
RainFusion~\cite{chen2025rainfusion2} accelerates generative
models using hardware-efficient block-sparse attention on
Ascend. However, in its MiniMax-H3~\cite{minimax2026h3} configuration,
it retains dense attention in the early transformer blocks,
limiting the overall speedup. We develop a highly efficient
coarse-to-fine video generation framework for Ascend NPUs.


\section{Additional Main Experiments}

To assess the stability of Ascend-H3, we report the mean and variance
of VBench scores across test cases and random seeds. As shown in
Table~\ref{tab:supp_main_comparison}, Ascend-H3 achieves the lowest
variance among the compared methods in Subject Consistency, Background
Consistency, Aesthetic Quality, and Imaging Quality. The qualitative
results in Figs.~\ref{fig:supp_case1} and~\ref{fig:supp_case2}, \ref{fig:supp_qualitative1},
\ref{fig:supp_qualitative2}, and~\ref{fig:supp_qualitative3} complement
these results by showing how Ascend-H3 preserves subject structure and
appearance over time across diverse scenes.

Ascend-H3 achieves a substantial speedup over dense H3 and RainFusion.
Compared with both baselines, Ascend-H3 renders more vivid colors
on the Christmas tree, finer textures on the dessert, and more distinct
layers in the mountains behind the bird.

Compared with VSA and VEDA, which generate directly at full resolution
using sparse attention, Ascend-H3 renders the background Christmas tree
in greater detail and the woman's hair with more natural motion in the
scene of two people embracing. It also produces more balanced
compositions with a stronger sense of depth in the scenes featuring
three dancers and three penguins. Compared with the closely related
SOL-H3 baseline, Ascend-H3 preserves subject structure and appearance
more consistently over time and renders finer visual details.

\newcommand{\std}[1]{{\color{gray}\scalebox{0.85}{$\pm #1$}}}

\begin{table*}[t]
\centering
\footnotesize
\setlength{\tabcolsep}{4pt}
\renewcommand{\arraystretch}{1.0}

\resizebox{\textwidth}{!}{%
\begin{tabular}{c|l|cccccc|c}
\toprule
\makecell[c]{\textbf{Video}\\\textbf{Length}} &
\makecell[c]{\textbf{Models}} &
\makecell[c]{\textbf{Subject}\\\textbf{Consistency}} &
\makecell[c]{\textbf{Background}\\\textbf{Consistency}} &
\makecell[c]{\textbf{Motion}\\\textbf{Smoothness}} &
\makecell[c]{\textbf{Aesthetic}\\\textbf{Quality}} &
\makecell[c]{\textbf{Imaging}\\\textbf{Quality}} &
\makecell[c]{\textbf{Overall}\\\textbf{Consistency}} &
\makecell[c]{\textbf{Overall}\\\textbf{Score}} \\
\midrule

\multirow{6}{*}{\makecell[c]{124\\Frames}}
& MiniMax-H3~\cite{minimax2026h3}
    & \underline{93.4}\std{5.1}\%
    & \textbf{94.0}\std{3.6}\%
    & \textbf{99.1}\std{0.5}\%
    & \underline{66.0}\std{6.3}\%
    & 69.6\std{8.3}\%
    & 27.9\std{7.1}\%
    & \underline{75.0\%} \\
& RainFusion~\cite{chen2025rainfusion2}
    & \textbf{93.5}\std{5.0}\%
    & 93.7\std{3.6}\%
    & \textbf{99.1}\std{0.6}\%
    & 65.3\std{6.3}\%
    & 68.1\std{9.2}\%
    & 26.7\std{7.2}\%
    & 74.4\% \\
& VSA~\cite{zhang2025vsa}
    & 93.2\std{4.4}\%
    & 93.0\std{2.9}\%
    & 98.8\std{0.7}\%
    & 64.7\std{7.3}\%
    & \underline{70.1}\std{7.5}\%
    & \underline{28.9}\std{6.4}\%
    & 74.8\% \\
& Veda~\cite{han2026veda}
    & \underline{93.4}\std{4.3}\%
    & 93.1\std{2.6}\%
    & 98.6\std{0.8}\%
    & 65.9\std{7.5}\%
    & 69.5\std{7.2}\%
    & \textbf{29.1}\std{5.7}\%
    & 74.9\% \\
& Sol-H3~\cite{li2026solh3}
    & 92.8\std{4.1}\%
    & 93.2\std{3.7}\%
    & 98.8\std{0.6}\%
    & 64.4\std{8.9}\%
    & 69.8\std{7.5}\%
    & 28.4\std{5.9}\%
    & 74.6\% \\
\cmidrule(l){2-9}
& Ours
    & \textbf{93.5}\std{3.8}\%
    & \underline{93.8}\std{2.8}\%
    & \underline{98.9}\std{0.5}\%
    & \textbf{66.1}\std{6.4}\%
    & \textbf{71.0}\std{4.9}\%
    & 28.8\std{5.6}\%
    & \textbf{75.4\%} \\
\midrule

\multirow{6}{*}{\makecell[c]{345\\Frames}}
& MiniMax-H3~\cite{minimax2026h3}
    & 91.4\std{6.8}\%
    & 89.6\std{3.4}\%
    & \textbf{99.0}\std{0.5}\%
    & 65.5\std{8.2}\%
    & \textbf{70.8}\std{5.5}\%
    & 29.0\std{6.5}\%
    & 74.2\% \\
& RainFusion~\cite{chen2025rainfusion2}
    & 88.6\std{6.6}\%
    & 89.6\std{3.5}\%
    & \textbf{99.0}\std{0.5}\%
    & 64.3\std{8.3}\%
    & 69.7\std{6.4}\%
    & \underline{29.4}\std{6.0}\%
    & 73.4\% \\
& VSA~\cite{zhang2025vsa}
    & 86.5\std{7.9}\%
    & 86.8\std{5.4}\%
    & 98.7\std{0.6}\%
    & \underline{66.4}\std{7.4}\%
    & 70.5\std{5.8}\%
    & 29.0\std{5.0}\%
    & 73.0\% \\
& Veda~\cite{han2026veda}
    & \underline{91.7}\std{4.1}\%
    & \textbf{90.8}\std{4.0}\%
    & 98.7\std{0.8}\%
    & 66.2\std{7.8}\%
    & 69.5\std{8.5}\%
    & \textbf{29.7}\std{4.6}\%
    & \underline{74.4\%} \\
& Sol-H3~\cite{li2026solh3}
    & 90.0\std{6.6}\%
    & 88.0\std{5.0}\%
    & \underline{98.9}\std{0.6}\%
    & 64.3\std{6.9}\%
    & 68.3\std{7.0}\%
    & 29.2\std{5.1}\%
    & 73.1\% \\
\cmidrule(l){2-9}
& Ours
    & \textbf{92.5}\std{3.4}\%
    & \underline{90.0}\std{4.1}\%
    & \underline{98.9}\std{0.4}\%
    & \textbf{66.7}\std{6.5}\%
    & \underline{70.6}\std{5.1}\%
    & 29.1\std{4.6}\%
    & \textbf{74.6\%} \\
\bottomrule
\end{tabular}%
}
\caption{
Quantitative comparison with MiniMax-H3~\cite{minimax2026h3}
and acceleration baselines on VBench~\cite{huang2024vbench}.
The overall score averages the six metrics. Best and second-best
scores are bold and underlined, respectively.
}
\label{tab:supp_main_comparison}
\end{table*}

\begin{table*}[t]
\centering
\footnotesize
\setlength{\tabcolsep}{4pt}
\renewcommand{\arraystretch}{1.2}

\resizebox{0.9\textwidth}{!}{%
\begin{tabular}{c|c|cccccc|c}
\toprule
\textbf{Stage} &
\textbf{Variants} &
\makecell[c]{\textbf{Subject}\\\textbf{Consistency}} &
\makecell[c]{\textbf{Background}\\\textbf{Consistency}} &
\makecell[c]{\textbf{Motion}\\\textbf{Smoothness}} &
\makecell[c]{\textbf{Aesthetic}\\\textbf{Quality}} &
\makecell[c]{\textbf{Imaging}\\\textbf{Quality}} &
\makecell[c]{\textbf{Overall}\\\textbf{Consistency}} &
\makecell[c]{\textbf{Overall}\\\textbf{Score}} \\
\midrule

\multirow{3}{*}{\makecell[c]{Coarse\\stage}}
& \textit{w/} Direct-DMD
    & 90.4\std{5.4}\%
    & 89.6\std{4.0}\%
    & 98.0\std{1.1}\%
    & \textbf{63.6}\std{7.6}\%
    & 70.0\std{10.2}\%
    & 29.0\std{5.6}\%
    & 73.4\% \\
& \textit{w/} Up-DMD
    & \textbf{93.0}\std{4.1}\%
    & \underline{91.8}\std{3.7}\%
    & \underline{98.6}\std{0.5}\%
    & 62.5\std{6.9}\%
    & \underline{70.0}\std{6.4}\%
    & \textbf{29.5}\std{5.5}\%
    & \underline{74.2\%} \\
& \textit{w/} CR-DMD
    & \underline{92.9}\std{3.9}\%
    & \textbf{92.4}\std{3.2}\%
    & \textbf{98.7}\std{0.5}\%
    & \underline{63.5}\std{6.5}\%
    & \textbf{70.6}\std{6.0}\%
    & \underline{29.3}\std{5.9}\%
    & \textbf{74.6\%} \\

\midrule

\multirow{3}{*}{\makecell[c]{Fine\\stage}}
& \textit{w/} C2F
    & 92.8\std{4.1}\%
    & 93.4\std{2.9}\%
    & \underline{98.8}\std{0.6}\%
    & \underline{65.4}\std{8.1}\%
    & \textbf{71.1}\std{4.7}\%
    & 28.7\std{6.2}\%
    & \underline{75.0\%} \\
& Ours ($\lambda = 0.4$)
    & \textbf{93.5}\std{3.8}\%
    & \underline{93.8}\std{2.8}\%
    & \textbf{98.9}\std{0.5}\%
    & \textbf{66.1}\std{6.4}\%
    & \underline{71.0}\std{4.9}\%
    & \underline{28.8}\std{5.6}\%
    & \textbf{75.4\%} \\
& Ours ($\lambda = 0.7$)
    & \underline{93.3}\std{3.7}\%
    & \textbf{93.9}\std{2.6}\%
    & \textbf{98.9}\std{0.6}\%
    & 64.5\std{7.5}\%
    & 70.5\std{5.4}\%
    & \textbf{29.3}\std{5.7}\%
    & 75.1\% \\

\bottomrule
\end{tabular}%
}
\caption{
Quantitative ablation results. The best and second-best scores
are highlighted in bold and underlined, respectively, with
rankings computed separately within the Coarse and Fine groups.
}
\label{tab:supp_ablations}
\end{table*}

\section{Additional Ablation Study}

We ablate the coarse and fine stages of Ascend-H3 and report the mean
and standard deviation of VBench scores across test cases and random
seeds in Table~\ref{tab:supp_ablations}.

At the coarse stage, Ascend-H3 with CRDMD achieves the highest mean
scores for background consistency, motion smoothness, and image
quality, with the lowest variability among the compared coarse-stage
variants. The qualitative examples show that CRDMD also helps Ascend-H3
produce richer scene compositions and mitigate the overly glossy
appearance that can arise from upsampling. Since poor framing at the
coarse stage is difficult to correct during refinement, Ascend-H3
establishes the framing early. In Fig.~\ref{fig:supp_对应intro}(a,b),
the entire person remains in view from the coarse stage onward.

At the fine stage, the \textit{w/ C2F} variant ($\lambda=0$) exhibits
relatively large standard deviations on consistency metrics
(Table~\ref{tab:supp_ablations}). Increasing $\lambda$ reduces
variability in consistency scores and increases variability in quality
scores. Among the settings tested, $\lambda=0.4$ balances the stability
of these two groups of metrics.

\begin{figure*}[t]
    \centering
    \includegraphics[width=\textwidth]{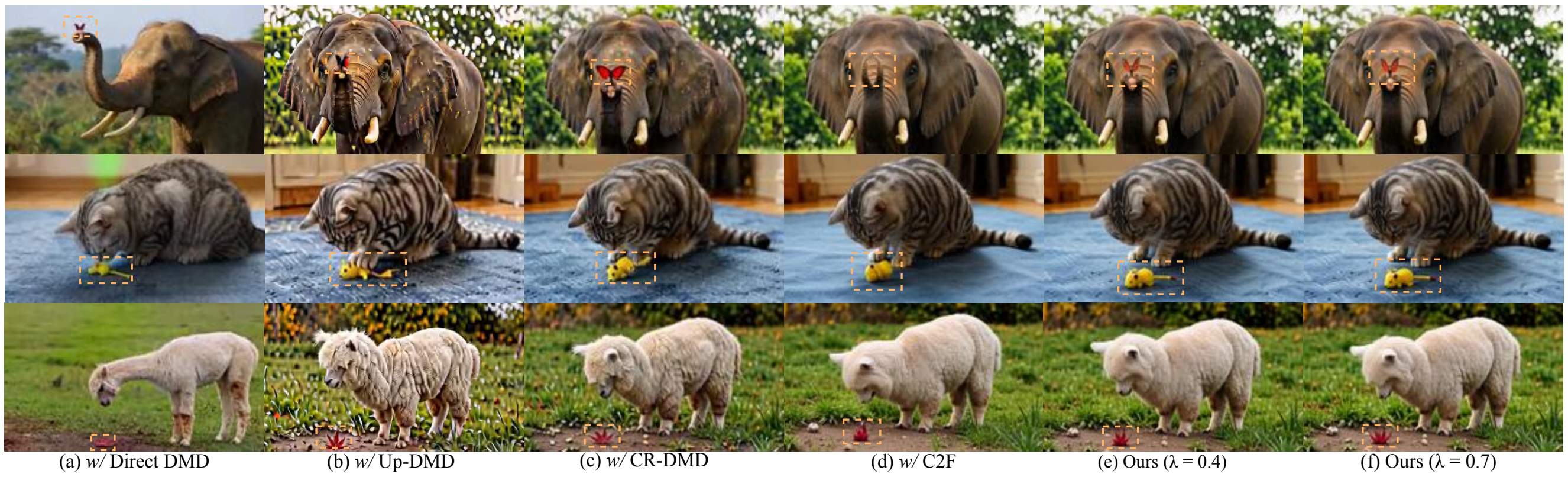}
    \caption{Qualitative ablations. We compare our method with alternative variants under controlled settings.}
    \label{fig:supp_qualitative_ablations}
\end{figure*}

\begin{figure*}[t]
    \centering
    \includegraphics[width=0.92\textwidth]{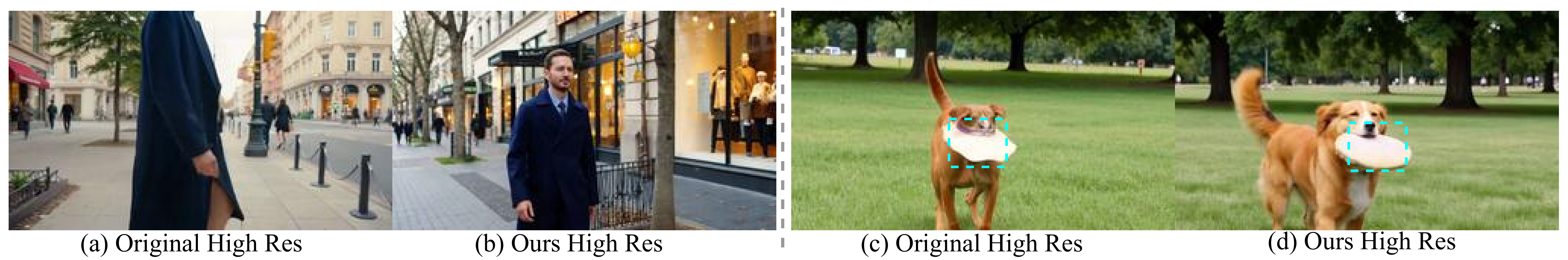}
    \caption{Qualitative results of our method on the examples shown in the introductory motivation figure.}
    \label{fig:supp_对应intro}
\end{figure*}

The additional qualitative ablations in
Fig.~\ref{fig:supp_qualitative_ablations} illustrate a corresponding
trade-off between preserving the coarse composition and rendering fine
details. At $\lambda=0$, refinement often disrupts an otherwise
well-composed coarse result. At $\lambda=0.4$, Ascend-H3 generally
preserves the coarse composition while adding well-defined visual
details, as also illustrated in panels~(c) and~(d) of
Fig.~\ref{fig:supp_对应intro}. At $\lambda=0.7$, Ascend-H3 preserves
the coarse structure more faithfully, with fine details often becoming
less pronounced.

Moreover, we present qualitative results for two coarse-to-fine
configurations of Ascend-H3, with the coarse stage operating at $1/3$
and $1/2$ of the target resolution, respectively. Both configurations
produce consistent, high-quality videos across diverse examples,
including landscapes, scenes with multiple subjects, and clips of
people speaking as shown in Fig.~\ref{fig:supp_qualitative_ablations1}.


\section{Adapting Sol-Attn to Ascend NPUs}
\label{sec:sol-attn-ascend}

We use Sol-Attn for video self-attention in the LTX refinement
stage. The original Ascend implementation computes selected
token-level attention and representative-level attention in separate
paths and combines their outputs using log-sum-exp weights. Our
implementation keeps 64-token routing blocks and adapts layout,
data movement, and softmax execution to Ascend.

\paragraph{Shared online softmax.}
Selected tokens and representatives of unselected blocks update the
same running softmax normalizer and output accumulator. A representative
uses the block-averaged value and a logit bias of $\log 64$ to account
for the block's 64 tokens. This removes an extra attention-output
merge and its intermediate reads and writes.

\paragraph{Packing selected KV blocks.}
We gather independently selected KV64 blocks into wider on-chip
tiles for the Ascend Cube units. Pairing two blocks in a KV128 tile
preserves the routing granularity while reducing tile overhead.
The released backend uses KV128 or KV256 tiles and can group
multiple tiles before updating the online softmax state.

\paragraph{Fused QKV preparation.}
A fused vector kernel prepares the QKV layouts and computes block
summaries for routing and representative attention in one pass,
with FP32 accumulation. The backend overlaps data transfers with
local work using double buffering and emits compact selected-block
indices for the attention kernel.

\paragraph{NZ layout for exact keys and values.}
We prepack token-level K and V once per attention invocation into
the Ascend NZ layout. The kernel transfers selected blocks from
this layout directly into L1. Scheduling consecutive query blocks
from the same head improves locality when their selected KV blocks
overlap.
\begin{table*}[t]
    \centering
    \small
    \providecommand{\SolLatencyPair}[3]{%
        \ensuremath{#1\to #2^{\textcolor{green!65!black}{#3}}}%
    }
    \caption{Single-Ascend 910B3 BF16 latency at $1344\times768$.
    Each
    attention row reports the mean of its own paired operator test
    at $\tau=1.25$ on fixed synthetic QKV, with the percentage
    reduction as a superscript. The last row reports the median
    sum of three synchronized LTX DiT forwards on identical
    per-length inputs, with the speedup as a superscript.}
    \label{tab:sol-attn-ascend-ablation}
    \begin{tabular*}{\textwidth}{@{\extracolsep{\fill}}p{0.48\textwidth}cc@{}}
        \toprule
        \textbf{Optimization}
        & \textbf{124 frames}
        & \textbf{345 frames} \\
        \midrule
        \multicolumn{3}{@{}l}{\textit{Single attention invocation (ms)}} \\
        Shared exact and representative online softmax
        & \SolLatencyPair{13.595}{12.012}{+11.65\%}
        & \SolLatencyPair{63.479}{56.038}{+11.72\%} \\
        On-chip KV64-to-KV128 pairing
        & \SolLatencyPair{14.879}{14.180}{+4.70\%}
        & \SolLatencyPair{73.724}{65.537}{+11.10\%} \\
        Fused QKV packing and block summaries
        & \SolLatencyPair{11.628}{10.174}{+12.51\%}
        & \SolLatencyPair{56.602}{52.546}{+7.17\%} \\
        NZ prepacking of exact K/V
        & \SolLatencyPair{9.650}{8.972}{+7.03\%}
        & \SolLatencyPair{51.828}{46.094}{+11.06\%} \\
        Exact/representative boundary packing and representative NZ
        & \SolLatencyPair{9.414}{9.056}{+3.80\%}
        & \SolLatencyPair{46.892}{45.156}{+3.70\%} \\
        \midrule
        \textbf{Three LTX DiT forwards (s), original to R5}
        & \SolLatencyPair{38.02}{31.90}{\mathbf{1.192}\times}
        & \SolLatencyPair{102.98}{63.69}{\mathbf{1.617}\times} \\
        \bottomrule
    \end{tabular*}
\end{table*}
\paragraph{Packing the boundary between exact and representative tokens.}
The R5 kernel places representatives immediately after the last
selected KV64 block. A tile can contain both types of token, which
removes up to 192 alignment positions per query block. Packing the
representative K and V into NZ also lets the kernel load them directly
into L1. The released dispatcher uses this path for five of the six
tested length and $\tau$ combinations and uses R4 for the short
clip at $\tau=1.5$.

For the full-model comparison, both backends use the same
LTX-2.5 Dev weights, distilled LoRA scale of $0.8$, input latents,
text context, and seed. We run in BF16 with CPU layer offload,
using two warm-up forwards and three timed requests per backend
and length. Both backends use the same three-step schedule
$\boldsymbol{\sigma}=(0.909375,\,0.725,\,0.421875,\,0)$
and $\tau=(1.0,\,1.25,\,1.5)$, with the same first-step fusion
using a mapped-latent weight of $0.1$. Sol-Attn replaces video
self-attention in 47 of the 48 DiT blocks. The first block, audio
self-attention, and cross-attention use the same dense operators
in both runs.

With the same prepared inputs, warm Stage~2 latency through RGB
decoding drops from $49.58$ to $44.66$\,s for the 124-frame input
and from $137.33$ to $102.10$\,s for 345 frames.

\section{Acceleration Details}

Our NPU-efficient VSA execution, deployment toolkit—including
Layer pruning, AdaLN precomputation, NPU quantization and communication-aware
hybrid parallelism are applied to the coarse stage. We present a
detailed comparison of their acceleration effects in this section.

\begin{figure}[t]
    \centering
    \includegraphics[width=0.69\linewidth]{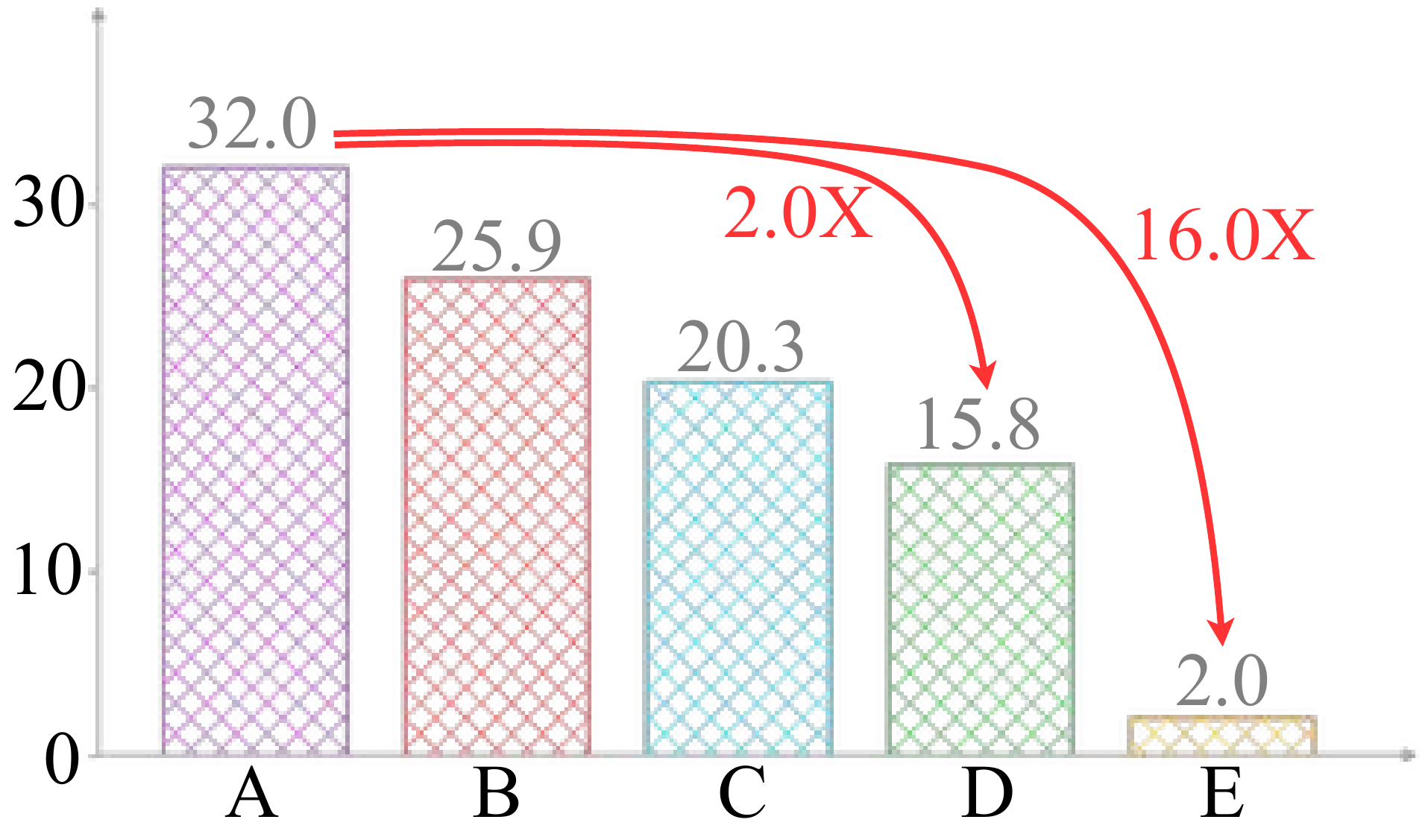}
    \caption{Latency under five Stage~1 DiT configurations for the
    124-frame setting at half resolution.
    \textbf{A} uses the original VSA in BF16 and computes AdaLN
    projections during inference.
    \textbf{B} switches to optimized VSA.
    \textbf{C} adds AdaLN precomputation, and \textbf{D} further adds
    W8A8 quantization.
    \textbf{A--D} run on one NPU. \textbf{E} runs configuration
    \textbf{D} on eight NPUs.}
    \label{fig:12res_124}
\end{figure}

\begin{figure}[t]
    \centering
    \includegraphics[width=0.7\linewidth]{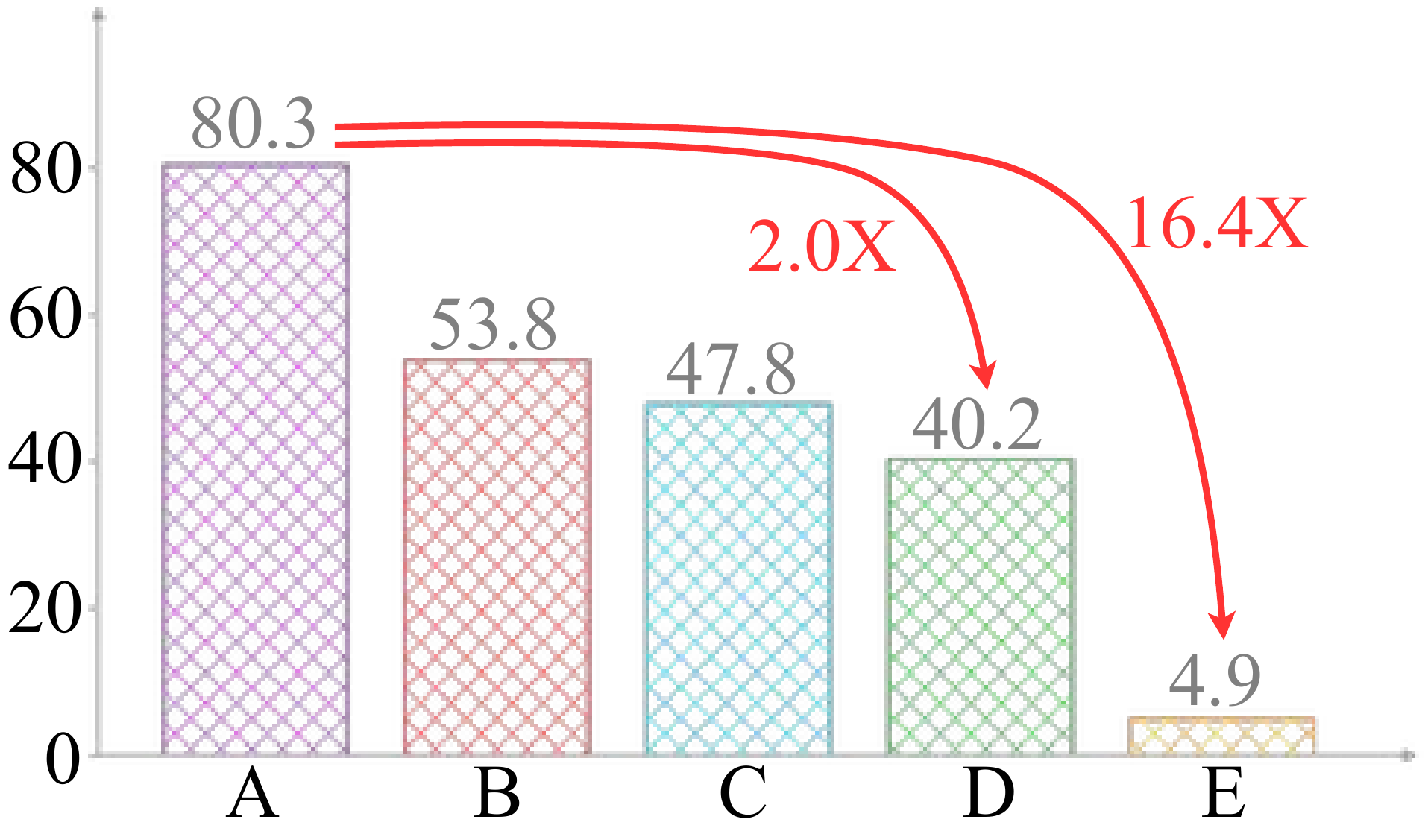}
    \caption{Latency under five Stage~1 DiT configurations for the
    345-frame setting at half resolution.
    \textbf{A} uses the original VSA in BF16 and computes AdaLN
    projections during inference.
    \textbf{B} switches to optimized VSA.
    \textbf{C} adds AdaLN precomputation, and \textbf{D} further adds
    W8A8 quantization.
    \textbf{A--D} run on one NPU. \textbf{E} runs configuration
    \textbf{D} on eight NPUs.}
    \label{fig:12res_345}
\end{figure}

\begin{figure}[t]
    \centering
    \includegraphics[width=0.7\linewidth]{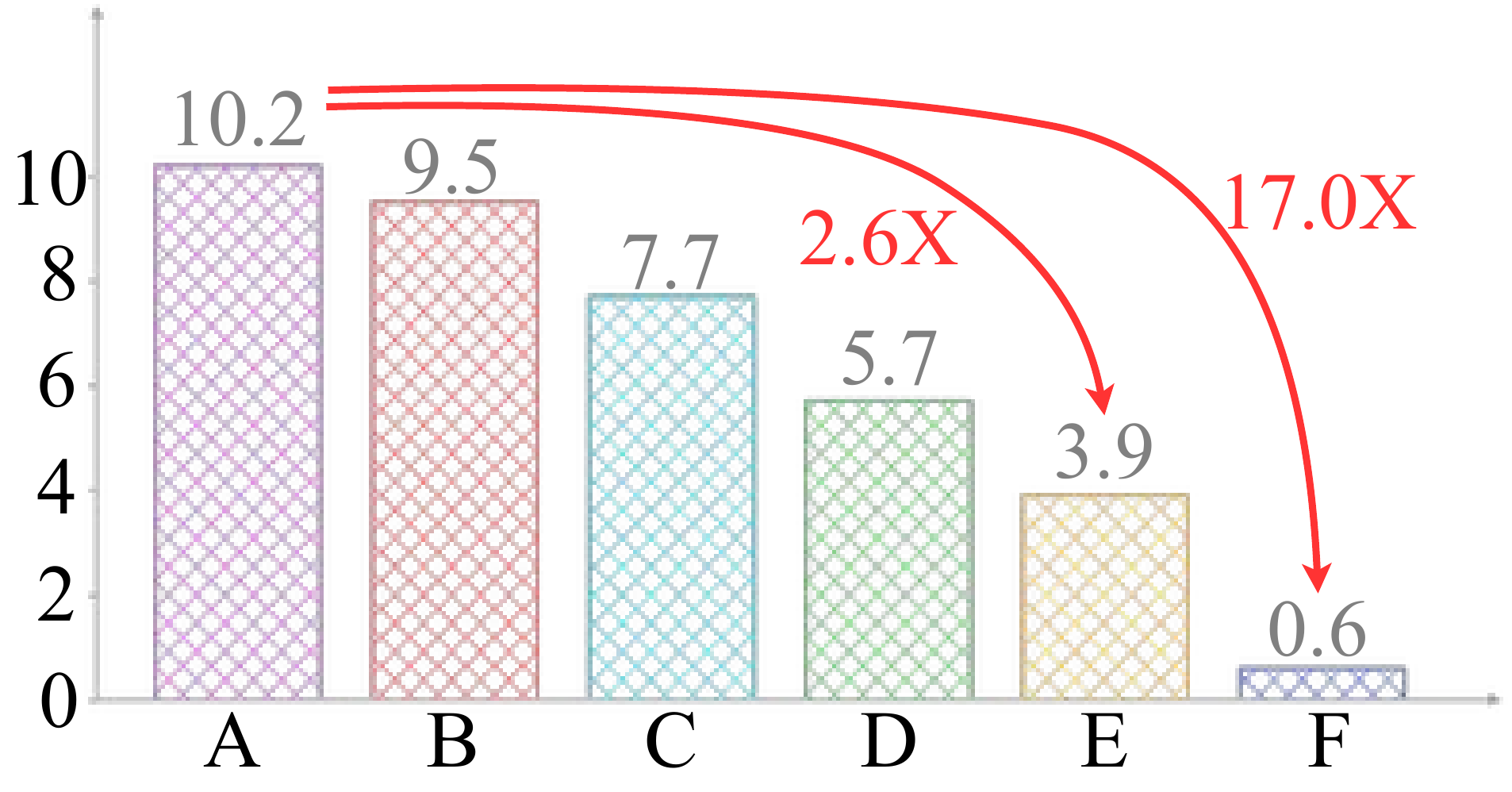}
    \caption{Latency under six Stage~1 DiT configurations for the
    124-frame setting at one-third resolution.
    \textbf{A} uses the original 50-layer DiT with the original VSA
    in BF16 and computes AdaLN projections during inference.
    \textbf{B} switches to optimized VSA.
    \textbf{C} prunes the DiT to 40 layers.
    \textbf{D} adds AdaLN precomputation, and \textbf{E} further adds
    W8A8 quantization.
    \textbf{A--E} run on one NPU. \textbf{F} runs configuration
    \textbf{E} on eight NPUs.}
    \label{fig:13res}
\end{figure}

\paragraph{NPU-efficient VSA execution.}
We report single-NPU BF16 H3 DiT latency for three workloads in
this order: half resolution with 124 frames, half resolution with
345 frames, and one-third resolution with 124 frames. Each run uses
50 transformer blocks and two warm-up steps, followed by four timed
steps at half resolution or two at one-third resolution.

To verify that the optimized implementation preserves VSA routing,
we replayed 180 attention inputs captured from H3 inference on
30 cases, feeding identical Q, K, V, and gate tensors to both
implementations. The original and optimized implementations
selected exactly the \textbf{same} Top-$k$ KV64 block sets for all 2,446,080
pairs of video query blocks and attention heads.

\begin{table*}[t]
    \centering
    \small
    \newcommand{\VSAPair}[4][green!65!black]{%
        $#2 \to #3^{\textcolor{#1}{#4}}$%
    }
    \caption{Single-NPU BF16 H3 DiT latency for the VSA ablations.
    Each row uses its own paired baseline. Cells show baseline and
    candidate latency in seconds. Superscripts give the signed latency
    reduction for individual ablations, with positive values indicating
    lower latency. The final row reports the overall speedup of the
    released V3 dispatcher.}
    \label{tab:vsa-latency-ablation}
    \begin{tabular*}{\textwidth}{@{\extracolsep{\fill}}p{0.37\textwidth}ccc@{}}
        \toprule
        \textbf{Optimization}
        & \textbf{Half, 124 frames}
        & \textbf{Half, 345 frames}
        & \textbf{Third, 124 frames} \\
        \midrule

        \multicolumn{4}{@{}l}{\textit{Custom Ascend C kernel and joint KV execution}} \\
        Custom kernel with multi-block online softmax
        & \VSAPair{29.25}{25.69}{+12.19\%}
        & \VSAPair{78.30}{61.88}{+20.97\%}
        & \VSAPair{10.13}{9.49}{+6.34\%} \\[0.4ex]
        On-chip KV64-to-KV128 pairing
        & \VSAPair{25.58}{25.38}{+0.78\%}
        & \VSAPair{61.78}{60.83}{+1.54\%}
        & \VSAPair[red!65!black]{9.59}{9.63}{-0.42\%} \\
        \addlinespace

        \multicolumn{4}{@{}l}{\textit{Boundary-aware KV packing}} \\
        Boundary compaction, direct Top-$k$ indexing, and fused data movement
        & \VSAPair{25.10}{24.88}{+0.88\%}
        & \VSAPair{58.86}{56.79}{+3.52\%}
        & \VSAPair{9.66}{9.63}{+0.39\%} \\[0.4ex]
        Complete KV64 blocks first
        & \VSAPair{24.88}{24.84}{+0.15\%}
        & \VSAPair{56.79}{56.20}{+1.04\%}
        & \VSAPair[red!65!black]{9.63}{9.99}{-3.75\%} \\
        \addlinespace

        \multicolumn{4}{@{}l}{\textit{Head scheduling and NZ prepacking}} \\
        Head-priority scheduling
        & \VSAPair{24.84}{24.55}{+1.19\%}
        & \VSAPair{56.20}{54.53}{+2.97\%}
        & \VSAPair[red!65!black]{9.99}{10.38}{-3.97\%} \\[0.4ex]
        NZ prepacking of complete K/V blocks
        & \VSAPair[red!65!black]{24.55}{24.89}{-1.41\%}
        & \VSAPair[red!65!black]{54.53}{54.65}{-0.23\%}
        & \VSAPair{10.38}{9.51}{+8.40\%} \\
        \midrule

        \textbf{Overall (original CANN to released V3)}
        & \VSAPair{31.97}{26.51}{\mathbf{1.206}\times}
        & \VSAPair{80.28}{54.07}{\mathbf{1.485}\times}
        & \VSAPair{10.21}{9.47}{\mathbf{1.078}\times} \\
        \bottomrule
    \end{tabular*}
\end{table*}

Table~\ref{tab:vsa-latency-ablation} reports the paired VSA ablations.
The custom kernel with multi-block online softmax and boundary
compaction reduce latency across all three workloads.
Head-priority scheduling improves both half-resolution workloads,
and NZ prepacking gives the largest individual latency reduction
at one-third resolution.
The overall CANN-to-V3 comparison corresponds to the first two bars
in Figs.~\ref{fig:12res_124}, \ref{fig:12res_345}, and~\ref{fig:13res}.

\textbf{Deployment Toolkit.}
The deployment toolkit includes layer pruning, AdaLN projection
precomputation, and W8A8 quantization on the NPU. We apply layer
pruning only at one-third resolution.
Figs.~\ref{fig:12res_124} and~\ref{fig:12res_345} show the cumulative
Stage~1 DiT speedups for the 124- and 345-frame settings at half
resolution, respectively. Fig.~\ref{fig:13res} shows the corresponding
ablation for the 124-frame setting at one-third resolution.
With VSA and the deployment toolkit fully enabled, the single-NPU
configurations achieve speedups of $2.0\times$, $2.0\times$, and
$2.6\times$ over their respective original single-NPU baselines.

\textbf{Communication-Aware Hybrid Parallelism.}
The main paper compares communication strategies on 2, 4, and 8 NPUs.
Here, we report latency using the fastest measured strategy for each
device count. The final bars in Figs.~\ref{fig:12res_124},
\ref{fig:12res_345}, and~\ref{fig:13res} show the fully optimized
Stage~1 DiT running on eight NPUs. These configurations achieve
speedups of $16.0\times$, $16.4\times$, and $17.0\times$ over their
respective original single-NPU baselines. 

\begin{table}[t]
    \centering
    \small
    \setlength{\tabcolsep}{4pt}
    \caption{Peak NPU memory (GiB) in timed inference runs.
    Alloc.\ denotes live allocations. Res.\ includes the allocator cache.}
    \label{tab:peak-npu-memory}
    \begin{tabular*}{\columnwidth}{@{\extracolsep{\fill}}lccccc@{}}
        \toprule
        \textbf{Metric} & \textbf{A} & \textbf{B}
        & \textbf{C} & \textbf{D} & \textbf{E} \\
        \midrule
        \multicolumn{6}{@{}l}{\textbf{Half, 124 frames}} \\
        H3 alloc.       &  5.31 & 3.82 & 3.35 & 2.99 & \textemdash \\
        Pipeline alloc. &  7.78 & 7.78 & 7.78 & 7.78 & \textemdash \\
        Pipeline res.   &  8.61 & 8.61 & 8.61 & 8.61 & \textemdash \\
        \addlinespace[3pt]
        \multicolumn{6}{@{}l}{\textbf{Half, 345 frames}} \\
        H3 alloc.       & 12.65 &  9.66 &  9.18 &  8.77 & \textemdash \\
        Pipeline alloc. & 14.95 & 14.99 & 14.95 & 14.99 & \textemdash \\
        Pipeline res.   & 16.03 & 15.38 & 16.03 & 15.38 & \textemdash \\
        \addlinespace[3pt]
        \multicolumn{6}{@{}l}{\textbf{Third, 124 frames}} \\
        H3 alloc.       &  3.17 & 2.74 & 2.74 & 2.22 & 1.87 \\
        Pipeline alloc. &  7.78 & 7.78 & 7.78 & 7.78 & 7.78 \\
        Pipeline res.   &  8.61 & 8.61 & 8.61 & 8.61 & 8.61 \\
        \bottomrule
            \vspace{-0.4cm}
    \end{tabular*}
    \vspace{-0.4cm}
\end{table}

\section{Peak NPU Memory}
\label{app:peak_npu_memory}

Table~\ref{tab:peak-npu-memory} reports peak NPU memory for the
single-NPU configurations in Figs.~\ref{fig:12res_124},
\ref{fig:12res_345}, and~\ref{fig:13res}. We report the maximum
over 10 paired cases per configuration. Each stage runs on one
NPU, and the pipeline peak is the maximum across H3, audio
decoding, and LTX Fusion.

The fully optimized single-NPU configurations reduce peak H3
allocation by $43.7\%$, $30.7\%$, and $41.0\%$ in the three
settings, respectively. The LTX stage determines the pipeline
peak in every configuration.

\section{Mobile Deployment Details}

To reduce the computational cost of mobile inference, we replace the
LTX2.5 DiT in Stage~2 with the SANA Video 2.0 DiT and use a single
denoising step. Table~\ref{tab:supp_mobile_runtime} reports the runtime
of each component.

\begin{table}[t]
    \centering
    \small
    \setlength{\tabcolsep}{3pt}
    \caption{Runtime breakdown of the mobile deployment pipeline.
    The total is the sum of the measured component runtimes.}
    \label{tab:supp_mobile_runtime}
    \begin{tabular}{@{}lrrr@{}}
        \hline
        Component & Time (s) & Time (min) & Share \\
        \hline
        Q2 text encoder                    & 158.1  & 2.64  & 4.5\%  \\
        H3 DiT (2 steps, 40 layers)        & 1080.7 & 18.01 & 31.0\% \\
        Audio decoding + AAC encoding      & 31.4   & 0.52  & 0.9\%  \\
        LBH upsampling ($3\times$) + mapper & 788.5  & 13.14 & 22.7\% \\
        SANA Video 2.0 DiT (1 step)         & 1172.0 & 19.53 & 33.7\% \\
        LTX decoding + MP4 encoding        & 250.5  & 4.18  & 7.2\%  \\
        \hline
        \textbf{Total} & \textbf{3481.2} & \textbf{58.02} & \textbf{100\%} \\
        \hline
    \end{tabular}
        \vspace{-0.4cm}
\end{table}

\section{Implementation Details of Cross-Resolution Distribution Matching Distillation}

\begin{algorithm}[t]
\caption{Cross-resolution distribution matching with adversarial supervision}
\label{alg:cr-dmd}
\small
\begin{algorithmic}[1]
\Require Student LoRA $\theta$, fake-score LoRA $\phi$,
         and discriminator head $\psi$
\Require Frozen teacher $S_T$ and latent upsampler $U$

\For{each student update}
    \For{$j=1,\ldots,5$}
        \State Obtain a matched real latent $z_r$ and a detached
               student latent $\bar z_v$ with text $c_j$.
        \State Compute $d_r=D_{\phi,\psi}(z_r,c_j,0)$ and
               $d_f=D_{\phi,\psi}(\bar z_v,c_j,0)$ on clean
               half-resolution latents.
        \State Update $\phi$ and $\psi$ using the fake-score objective and
               $\mathcal{L}_D=\operatorname{softplus}(-d_r)
               +\operatorname{softplus}(d_f)$.
    \EndFor
    \State Freeze $\phi,\psi$ and roll out the student for four steps
           to obtain $(\hat z_v,\hat z_a,\hat\epsilon_L)$.
    \State Lift the video noise and add its orthogonal complement
           $\epsilon_H \gets \operatorname{Lift}(\hat\epsilon_L)
           +\epsilon_H^\perp$.
    \State Form the noisy high-resolution query
           $q_H \gets \operatorname{Noise}_t(U(\hat z_v),\epsilon_H)$.
    \State Evaluate $S_T$ and $S_\phi$ on the same $q_H$ and
           compute the video and audio pDMD terms.
    \State Compute $\mathcal{L}_{\mathrm{GAN}}^G
           =\operatorname{softplus}(-D_{\phi,\psi}(\hat z_v,c,0))$
           on the clean half-resolution latent.
    \State Update only $\theta$ with $\mathcal{L}_G$.
           Backpropagate the video pDMD gradient through $U$.
\EndFor
\end{algorithmic}
    \vspace{-0.4cm}
\end{algorithm}

The student generates low resolution videos using four denoising
steps. For cross-resolution distribution matching, its predicted
clean video latents are mapped to $1344\times768$ through a frozen latent upsampler. The pretrained teacher and the fake-score
network are evaluated on the same noisy high-resolution query.
We lift the student's low-resolution noise estimate and complement
it with noise in the orthogonal high-resolution subspace.
Gradients propagate through the frozen upsampler to the student.

Adversarial supervision operates on clean half-resolution video
latents before upsampling. The discriminator shares the first
25 transformer blocks of the dense fake-score network and uses
a lightweight 3D convolutional head to produce one logit per video.
Real and generated samples use consistent latent preprocessing,
matched text conditions, and fixed zero audio. The backbone is
initialized from pretrained H3 and adapted with rank-128 LoRA,
whose B factors are initialized to zero. The discriminator head
is randomly initialized with a fixed seed.

We continue training the student's existing rank-64 FM LoRA.
The fake-score LoRA and discriminator head are updated five times
per student update. During each student update, the fake-score
network and discriminator head are frozen, and the student
receives both pDMD and adversarial gradients. We use non-saturating
logistic adversarial losses and optimize
\[
\mathcal{L}_{G}
=
0.8\,\mathcal{L}_{\mathrm{pDMD}}^{\mathrm{video}}
+
0.8\,\mathcal{L}_{\mathrm{pDMD}}^{\mathrm{audio}}
+
0.01\,\mathcal{L}_{\mathrm{GAN}}^{G}.
\]
The learning rates are $5\times10^{-6}$ for the student LoRA and
$10^{-5}$ for both the fake-score LoRA and discriminator head.


\section{Hyperparameters for Video Generation Experiments}
\label{app:video_generation_hyperparameters}

This section summarizes the three
H3-to-LTX generation settings. Both stages use one conditional
prediction per denoising step, equivalent to a classifier-free
guidance (CFG) scale of $1$.

\paragraph{Stage~1.}
H3 jointly denoises video and audio using a shifted Euler schedule.
The video and audio shifts are $(12,3)$ at half resolution and
$(4,6)$ at one-third resolution. The corresponding noise schedules
are
\begin{align*}
    \boldsymbol{\sigma}_{v}^{1/2}
        &= (1,\,0.972973,\,0.923077,\,0.8,\,0), \\
    \boldsymbol{\sigma}_{a}^{1/2}
        &= (1,\,0.9,\,0.75,\,0.5,\,0), \\
    \boldsymbol{\sigma}_{v}^{1/3}
        &= (1,\,0.8,\,0), \\
    \boldsymbol{\sigma}_{a}^{1/3}
        &= (1,\,0.857143,\,0),
\end{align*}
where $v$ and $a$ denote video and audio, respectively, and $0$ is
the terminal noise level. The pruned one-third-resolution
configuration retains 40 H3 Transformer blocks.

\paragraph{Stage~2.}
Stage~2 uses the three-step noise
schedule
$\boldsymbol{\sigma}_{\mathrm{LTX}}
=(0.909375,\,0.725,\,0.421875,\,0)$,
SOL attention parameters $\tau=(1.0,\,1.25,\,1.5)$,
and a distilled LoRA scale of $0.8$.
After the first denoising prediction, we blend the predicted
clean video latent with the mapped H3 latent using weights
of $0.9$ and $0.1$, respectively. We then re-noise the fused
latent to $\sigma=0.725$ using the initial video noise and
complete the remaining steps with Euler updates.
The final MP4 uses the audio decoded from Stage~1.

\begin{figure}[t]
    \centering
    \includegraphics[width=\linewidth]{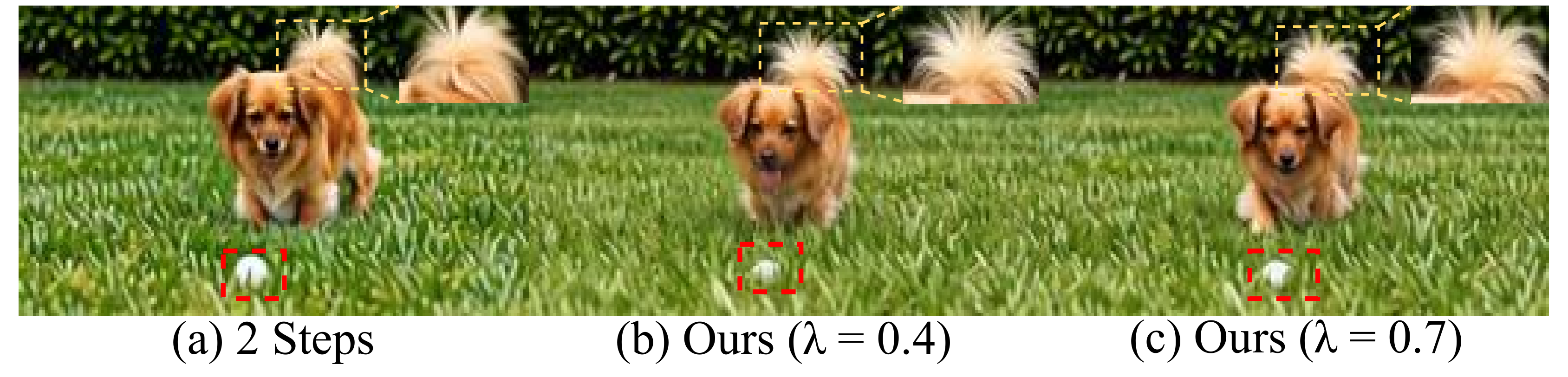}
        \vspace{-0.1cm}
    \caption{
    Qualitative comparison of Stage~2 refinement settings:
    two-step refinement without BIR, three-step direct latent
    fusion with mapped-latent weight $0.4$, and three-step BIR
    with mapped-latent weight $0.7$.
    }
    \vspace{-0.2cm}
    \label{fig:stage2_steps}
\end{figure}

We additionally evaluate a two-step variant without BIR using the
Stage~2 schedule provided by LTX-2.5,
$\boldsymbol{\sigma}_{\mathrm{LTX}}^{(2)} = (0.625,\,0.4,\,0)$.
As shown in Fig.~\ref{fig:stage2_steps}, the two-step variant preserves
the overall object structure, with visible blur in the grass and the
dog's tail. The three-step variants render individual blades of grass
and the dog's tail more clearly. We therefore use three refinement
steps in the final configuration.

\begin{figure*}[t]
    \centering
    \includegraphics[width=\textwidth]{figures/see1.pdf}
    \caption{Qualitative comparison of videos generated by different methods based on MiniMax-H3~\cite{minimax2026h3}. Our Ascend-H3 generates videos
with consistent content and smooth motion while preserving fine-grained visual details, resulting in improved aesthetic quality.}
    \label{fig:supp_case1}
\end{figure*}

\begin{figure*}[t]
    \centering
    \includegraphics[width=\textwidth]{figures/see2.pdf}
    \caption{Qualitative comparison of videos generated by different methods based on MiniMax-H3~\cite{minimax2026h3}. Our Ascend-H3 generates videos
with consistent content and smooth motion while preserving fine-grained visual details, resulting in improved aesthetic quality.}
    \label{fig:supp_case2}
\end{figure*}

\begin{figure*}[t]
    \centering
    \includegraphics[width=0.9\textwidth]{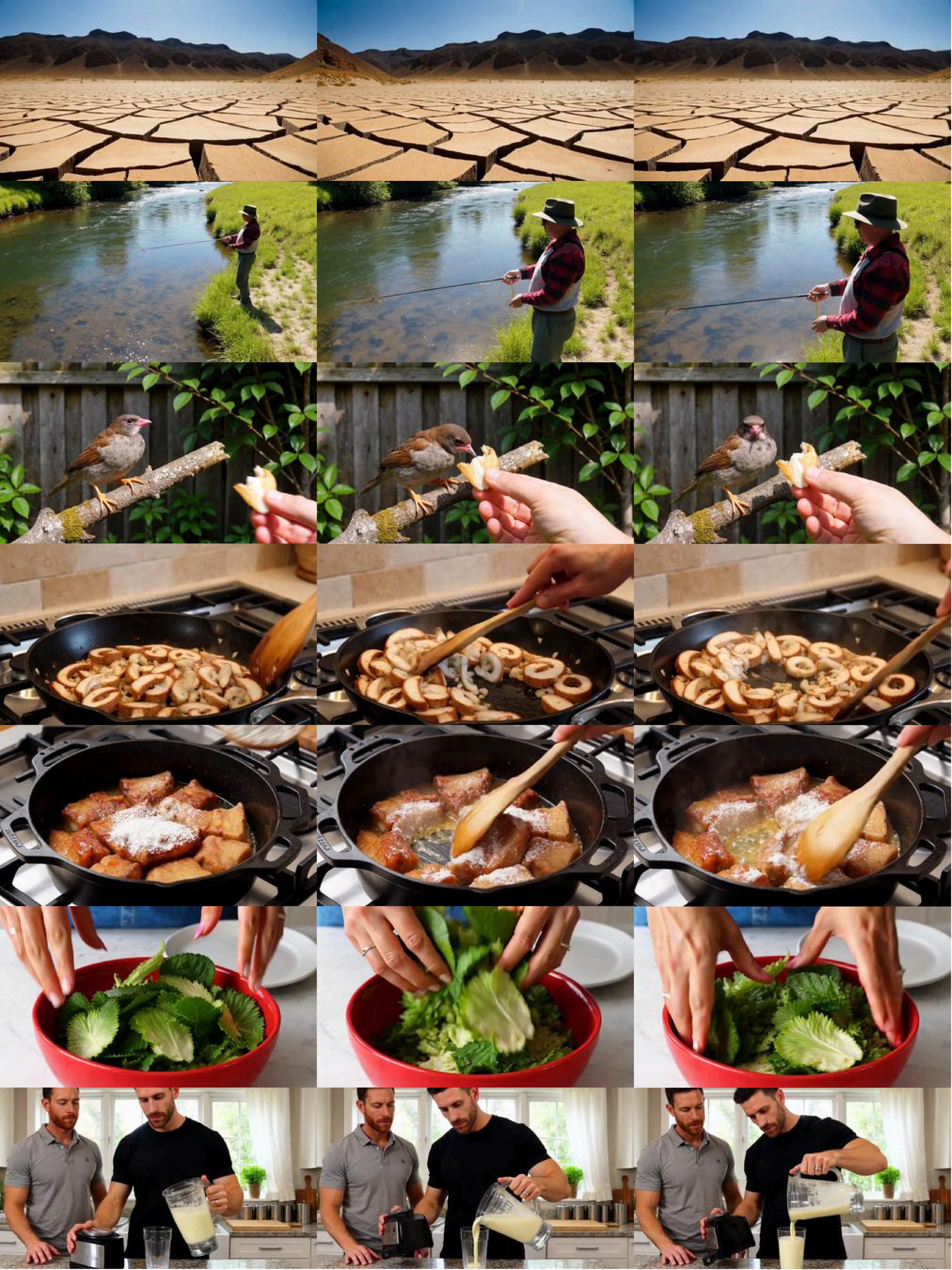}
    \caption{Qualitative results generated by our Ascend-H3.}
    \label{fig:supp_qualitative1}
\end{figure*}

\begin{figure*}[t]
    \centering
    \includegraphics[width=0.9\textwidth]{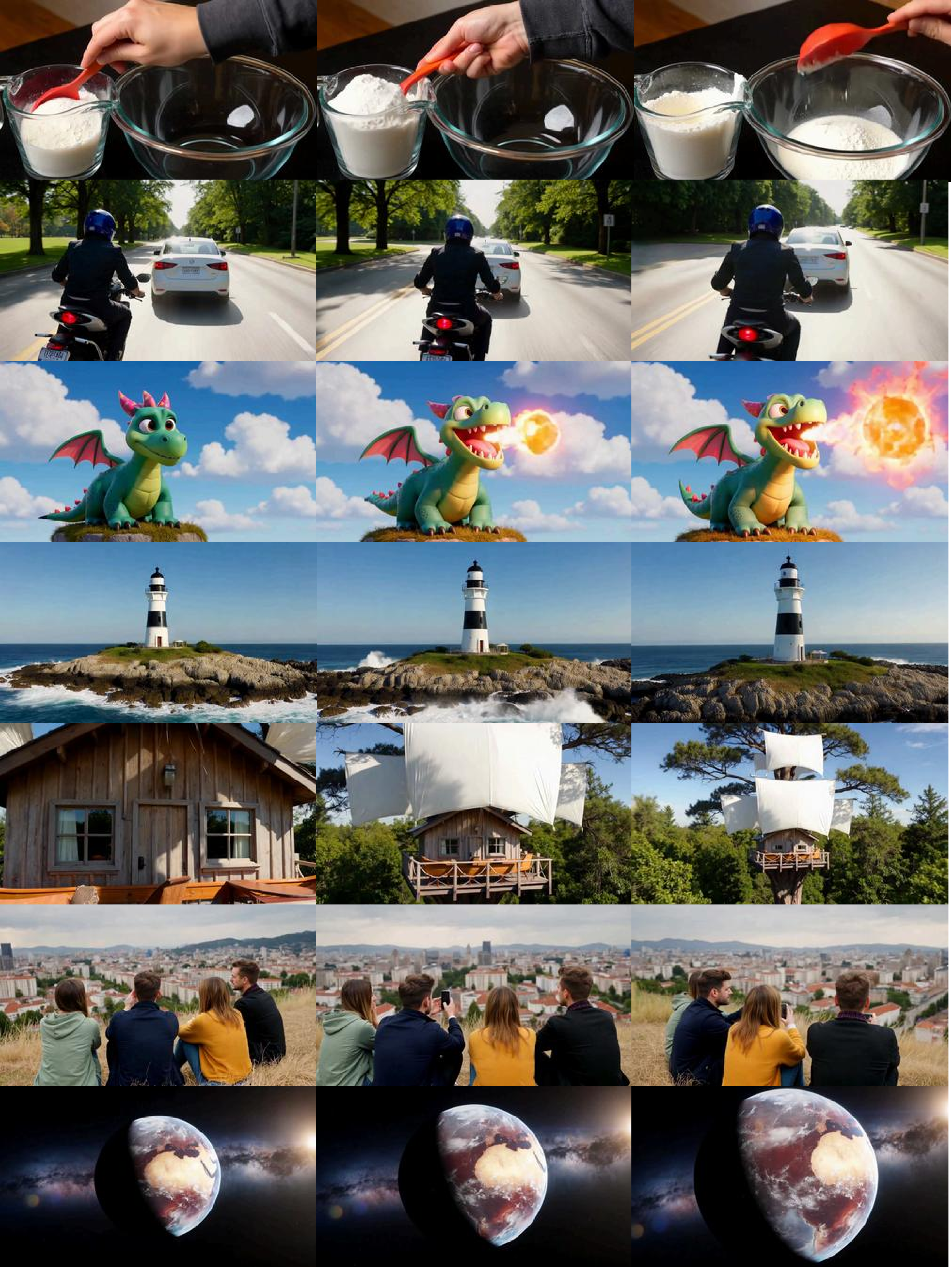}
    \caption{Qualitative results generated by our Ascend-H3.}
    \label{fig:supp_qualitative2}
\end{figure*}

\begin{figure*}[t]
    \centering
    \includegraphics[width=0.9\textwidth]{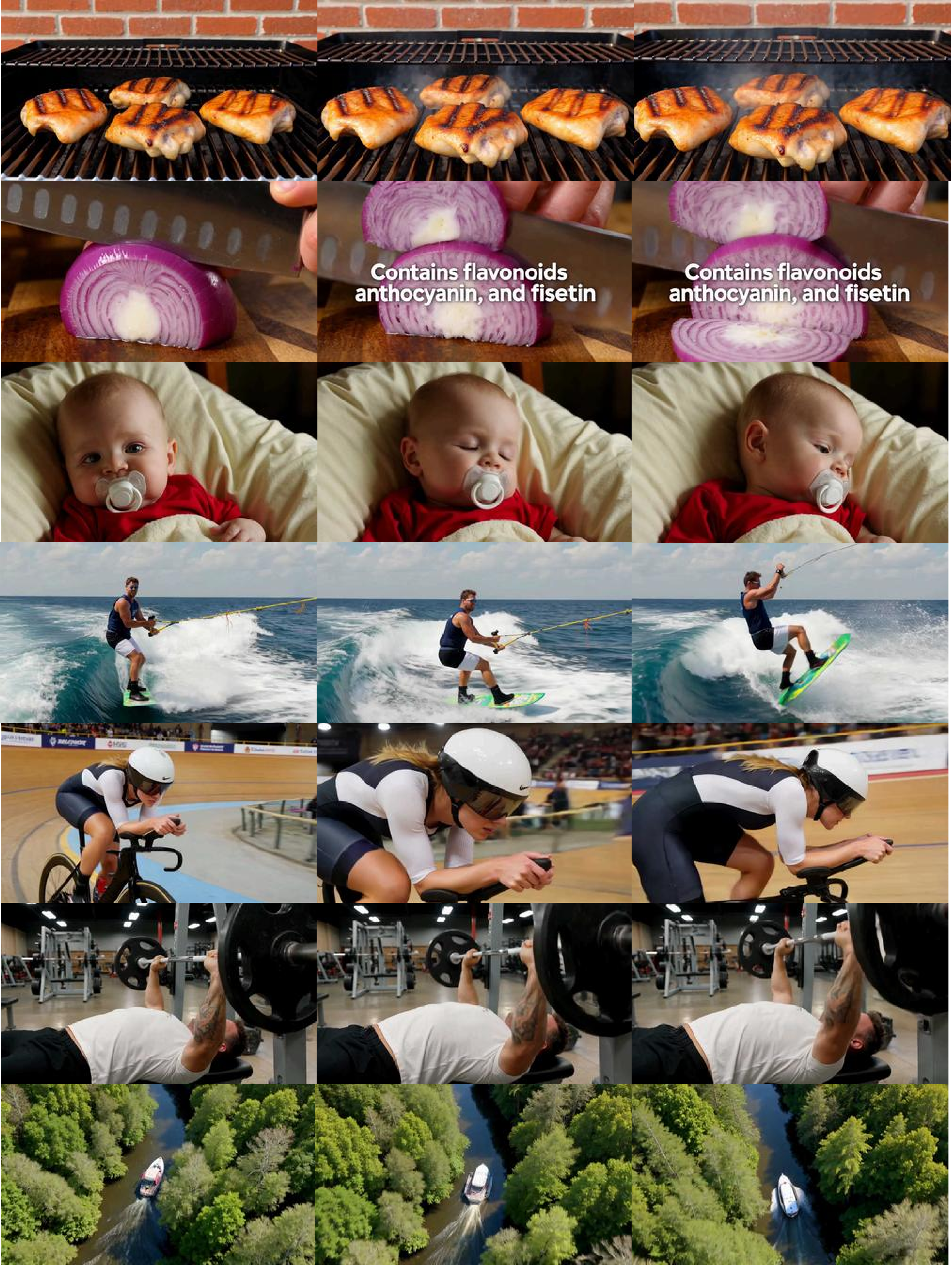}
    \caption{Qualitative results generated by our Ascend-H3.}
    \label{fig:supp_qualitative3}
\end{figure*}

\begin{figure*}[t]
    \centering
    \includegraphics[width=0.9\textwidth]{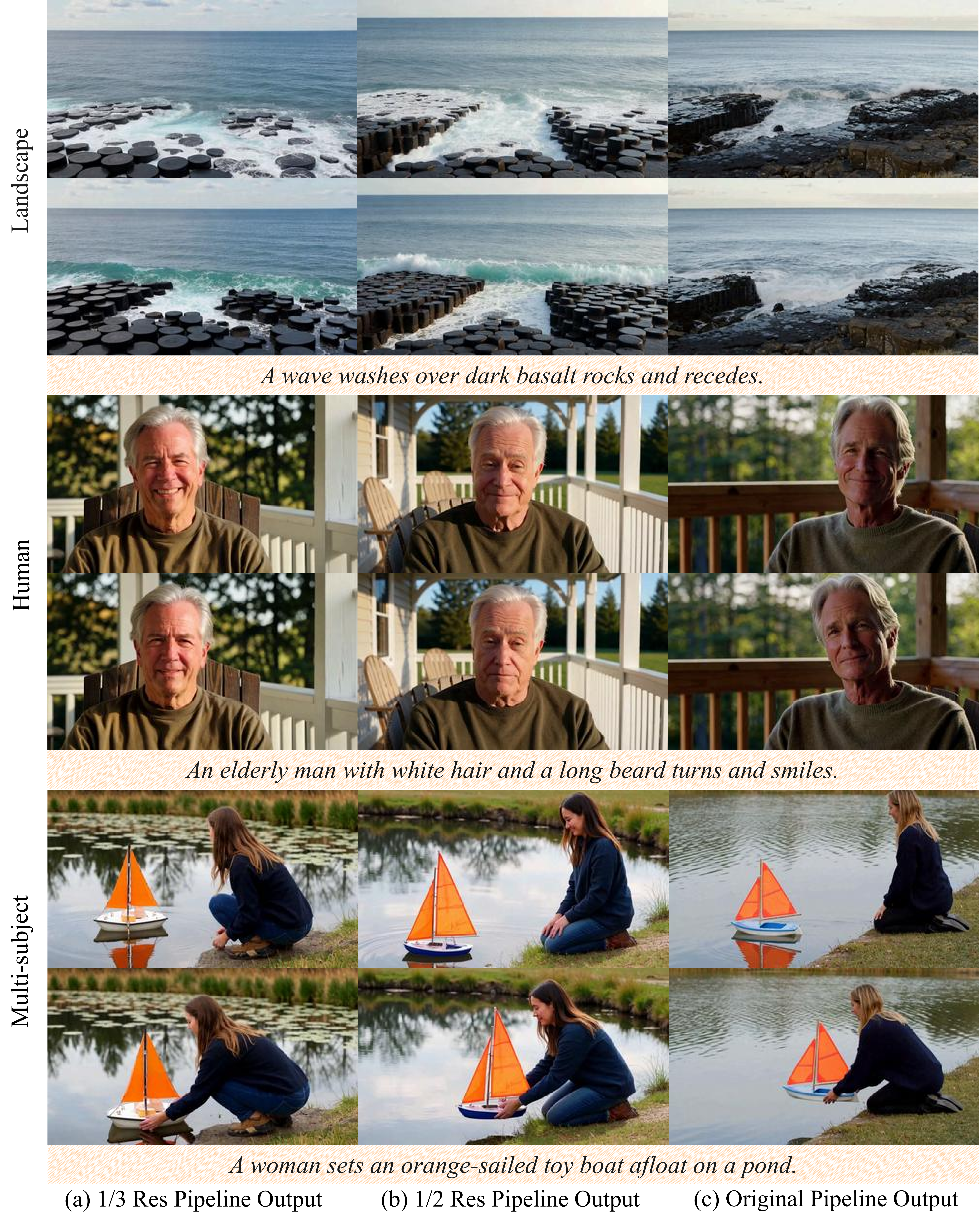}
    \caption{Qualitative results.}
    \label{fig:supp_qualitative_ablations1}
\end{figure*}


\clearpage
\vsize=\textheight\relax\begin{tcolorbox}[
  title=Prompts for Video Generation,
  colframe=black!20,
  colback=white,
  coltitle=black,
  fonttitle=\bfseries,
  breakable,
  shrink break goal=\baselineskip
]
\footnotesize
\textbf{Figure 1 – Video grid.}\\
Images are arranged starting from the top-left corner, ordered row-wise from left to right and from top to bottom. 
The prompts are listed below in the same order. 
\begin{enumerate}[leftmargin=1.2em,itemsep=2pt]
  \item A narrow stream winds through a mossy cedar forest, carrying a few golden leaves around smooth stones. Thin morning mist drifts between the stationary tree trunks. Wide tripod view with delicate moving water in the foreground, soft green light, one continuous shot.

    \item A cheerful teenage boy with short dark hair wearing a casual T-shirt stands in a sunlit park. He turns toward the camera and gives a natural smile. Bright blue sky and green trees in the background, vivid saturated colors, realistic details, fixed camera. A single continuous five-second shot. No text or logos.

  \item integrated multimodal description: [Shot 1] Cinematic, a medium tracking shot taken at the animal's eye level, the camera trucks left at a steady speed to follow the subject perfectly. An adult leopard with a sleek, muscular build and a vibrant golden coat marked by distinct, sharp black rosettes occupies the center frame. The background is heavily blurred due to a shallow depth of field, rendering a lush natural habitat of dark green trees and dense foliage into soft, out-of-focus shapes. Warm, dappled sunlight filters down from the upper right, casting shifting highlights across the leopard's back as it passes through the natural canopy. The leopard walks smoothly and gracefully on all fours from the right side of the frame toward the left. Its large paws step rhythmically over a textured forest floor of dry brown leaves and low green ferns. With each fluid stride, its shoulder muscles ripple visibly beneath its spotted fur. The leopard keeps its head slightly lowered, its intense gaze fixed straight ahead, while its long tail sways gently behind it to maintain balance as it seamlessly navigates the vibrant surroundings.

overall soundscape: A continuous, gentle rustle of low-lying brush is clearly heard as the animal moves through the vegetation. Distinct, rhythmic crunches and soft thuds are audible in the foreground each time the leopard's heavy paws compress the dry leaves and twigs on the ground. A faint ambient breeze and occasional distant bird chirps play in the background, creating a serene but untamed natural atmosphere.

non diegetic music: A low, sustained cello drone with a slow, subtle rhythmic bass pulse, creating a tense and focused wildlife documentary atmosphere without any dramatic swell.

    \item integrated multimodal description: [Shot 1] Cinematic, medium shot, eye-level angle, with a slow push in. The camera captures a young adult character from behind, standing against a vast open horizon during a vibrant sunset that fills the sky with rich orange and golden-yellow hues. The character wears a sleek, fitted black leather jacket featuring structured, rigid white shoulder pads and a high, stiff white collar. Their exceptionally long, straight white hair flows down their back, catching the warm, directional golden light of the setting sun, which casts long, soft shadows toward the camera. A gentle breeze lightly ripples the ends of the bright white hair. As the camera pushes closer, the character slowly pivots over their right shoulder to face the lens directly. The smooth movement causes the heavy black leather and pristine white fabric of the jacket to shift and crease visibly. As they complete the turn, the camera settles into a medium close-up on their face. The character has pale, flawless skin and sharp aristocratic features, holding a deeply serious, unwavering expression with a tightly set jaw and focused eyes. The golden sunlight intensely illuminates the right side of their face, highlighting their stern brow, while the left side falls into a deep, atmospheric shadow.

overall soundscape: A continuous, low hollow whistle of ambient wind is audible in the background. A distinct, heavy rustle of thick leather and stiff fabric is clearly heard in the foreground as the character turns, accompanied by the subtle, dull crunch of a heavy boot pivoting on an unseen rough surface.

non diegetic music: A slow-tempo ambient track featuring a sustained, low-pitched analog synth drone and a sparse, repeating cello drone. The instrumentation maintains a steady dynamic level throughout the sequence without any melodic swells or percussive beats.

  \item A polished cinematic title reveal in one continuous five-second shot. Centered in the frame, large, clean, perfectly legible white sans-serif letters spell exactly "Ascend-H3". Preserve this exact capitalization and the single hyphen, with Ascend on the left and H3 on the right. The full title stays on one line, facing the camera, sharp, steady, and unobstructed with generous margins from beginning to end. A cinematic winter landscape fills the background behind the title: fresh deep snow, frosted pines and distant rugged alpine peaks under a blue dusk sky. Fine snow falls gently beyond the letters and soft amber light on the horizon catches the snow. Dark blue mountain shadows directly behind the white lettering give it strong contrast. The landscape fills the entire screen. A locked camera holds the composition throughout; the only text is the title.
  
  \item A polished cinematic title reveal in one continuous five-second shot. Centered in the frame, large, clean, perfectly legible white sans-serif letters spell exactly "Ascend-H3". Preserve this exact capitalization and the single hyphen, with Ascend on the left and H3 on the right. The full title stays on one line, facing the camera, sharp, steady, and unobstructed with generous margins from beginning to end. A lush flower garden fills the background behind the title: beds of magenta, violet and coral flowers line a winding stone path, with arching greenery and soft sunbeams beyond. Blossoms and leaves move gently in the breeze. Deep green foliage behind the white lettering keeps it easy to read. The garden fills the entire screen. A locked camera holds the composition throughout; the only text is the title.

  \item A polished cinematic title reveal in one continuous five-second shot. Centered in the frame, large, clean, perfectly legible white sans-serif letters spell exactly "Ascend-H3". Preserve this exact capitalization and the single hyphen, with Ascend on the left and H3 on the right. The full title stays on one line, facing the camera, sharp, steady, and unobstructed with generous margins from beginning to end. A sweeping green meadow fills the background behind the title: tall green grasses ripple in the foreground, a few golden seed heads catch the late afternoon light, and the rolling field stretches to a distant stand of trees. Light clouds drift over layered hills. The white lettering stays clear against shaded emerald grass. The landscape fills the entire screen. A locked camera holds the composition throughout; the only text is the title.

  \item A beautiful adult Chinese woman with long flowing dark hair stands in a lush garden full of vivid colorful flowers. She looks toward the camera and smiles warmly as a light breeze moves her hair. Rich saturated colors, warm natural sunlight, photorealistic detail, fixed camera. A single continuous five-second shot. No text or logos.

  \item A still alpine lake reflects a snow-covered mountain range while a light breeze sends small ripples across the foreground. A strip of low cloud moves slowly along the far slope. Wide panoramic composition, clear dawn light, locked camera, one continuous shot.

\end{enumerate}

\vspace{6pt}
\textbf{Figure 2 – Video Examples.}
\begin{enumerate}[leftmargin=1.2em,itemsep=2pt]
  \item A cinematic medium full-body shot of an adult in a dark blue coat walking naturally along a city sidewalk. The person is prominent, occupying about half the frame, with a relaxed, consistent walking gait and clear facial and clothing details. Shop windows, street trees, pavement, passing pedestrians and softly reflected city light form a rich, recognizable background. The camera tracks smoothly beside the person in one continuous shot, keeping their full body and the surrounding street visible.

  \item Single continuous five-second photorealistic shot at natural speed. In a grassy park, a medium-sized dog jumps once to catch a soft flying disc and lands on all four paws. Keep the full dog visible, grass in front, and a few distant trees behind. Sound: Paws on grass, a soft disc bite, distant park ambience. Keep the principal action clear and the background secondary. Believable physical contact and consistent objects; no cuts, montage, captions, readable text, logos, watermark, speech, or added soundtrack.
\end{enumerate}

\vspace{6pt}
\textbf{Figure 7 – Case Study.}
\begin{enumerate}[leftmargin=1.2em,itemsep=2pt]
  \item A barista tilts a white ceramic cup and pours a thin stream of steamed milk from a small steel pitcher, forming a simple white heart in brown coffee. Warm cafe lighting, tight overhead angle, steady hands, a single continuous close-up.

  \item integrated multimodal description: [Shot 1] Cinematic, a wide shot in a dense, snow-covered forest during a overcast winter afternoon. A brown and white wolf (S1) with thick, fluffy fur and distinctive patches of russet and cream moves rapidly from the left background toward the right foreground through deep, powdery white snow. The ground is heavily blanketed with snow that sprays upward in small crystalline clouds under the wolf's agile, padding paws. The surrounding forest is composed of tall, dark pine trees with snow-laden branches, and the camera tracks the wolf steadily as it maintains a graceful, flowing gait, its head held forward and ears alert. The lighting is diffused and cool-toned, filtering through the high canopy and highlighting the texture of the wolf’s coat against the stark, monochromatic snowy backdrop.

    overall soundscape: The soft, rhythmic crunching of deep snow under heavy paws is dominant in the foreground, accompanied by the muted, hollow whistling of wind moving through dense pine needles. A rhythmic, muffled rustling of thick fur rubbing against branches is audible each time the wolf passes close to the trees.
    
    non diegetic music: A minimalist, low-frequency atmospheric soundscape with faint, sparse strikes of a wooden percussion instrument, maintaining a steady, driving pulse that mirrors the wolf's pace.

    \item A fennec fox sits on a wind-shaped sand dune, raises its large ears, and blinks as a thin veil of sand skims past. Warm golden light outlines its pale fur. Intimate low-angle close-up with distant dunes softly blurred, a single continuous shot.

    \item integrated multimodal description: [Shot 1] Cinematic, a medium long shot captures a man in a crisp, unbuttoned white cotton shirt and matching white trousers leading a large black and white cow across a vibrant green grassy field. The man holds a thin, worn leather lead rope connected to the cow's halter, walking in a wide, steady circle while the cow moves in sync behind him. The background features several colorful canvas exhibition tents under a bright, natural daylight sky. The camera uses a tracking shot to follow their circular movement, keeping both subjects centered as the man gently guides the animal through the grass. The man periodically glances back at the cow, his facial expression neutral and focused on the task, while the cow keeps its head low, its hooves pressing into the turf with rhythmic, soft thuds.

    overall soundscape: The ambient soundscape consists of the distinct, muffled thuds of cow hooves on soft grass, combined with the faint, persistent rustle of fabric from the man's white shirt as he walks. In the background, there is a soft, unintelligible murmur of a distant crowd, consistent with a fair, which remains consistently low and provides a sense of open-air space.
    
    non diegetic music: N/A

    \item integrated multimodal description: [Shot 1] Cinematic, the camera holds a Static Shot with an extreme wide angle, framing a vast, undulating desert landscape. In the midground, a solitary adult woman walks slowly from the left side of the frame toward the center. She has long dark hair blowing freely and wears a vibrant, crimson-red chiffon dress with a long, flowing skirt that billows intensely in the wind. The surrounding setting consists of endless, fine-grained sand with large, rolling dunes towering into the background. The lighting originates from the setting sun near the distant horizon, casting a strong, directional golden-amber glow across the scene and carving deep, elongated shadows on the leeward slopes of the dunes. As the woman continues her steady trek, she keeps her head faced forward, her arms swaying naturally, while the sheer red fabric of her dress forcefully whips backward against her legs, emphasizing her small scale against the immense environment.

    overall soundscape: A continuous, loud gusting wind dominates the foreground, accompanied by the distinct, rhythmic whipping and rustling of the chiffon dress fabric snapping in the breeze. Beneath the wind, the soft, muffled crunching of footsteps on fine dry sand is barely audible with each step the woman takes.
    
    non diegetic music: A slow-tempo acoustic score featuring sustained, low-register solo cello bowing, accompanied by a sparse, echoing ambient synthesizer pad with no percussion.

    \item integrated multimodal description: [Shot 1] Cinematic, a medium tracking shot taken at the animal's eye level, the camera trucks left at a steady speed to follow the subject perfectly. An adult leopard with a sleek, muscular build and a vibrant golden coat marked by distinct, sharp black rosettes occupies the center frame. The background is heavily blurred due to a shallow depth of field, rendering a lush natural habitat of dark green trees and dense foliage into soft, out-of-focus shapes. Warm, dappled sunlight filters down from the upper right, casting shifting highlights across the leopard's back as it passes through the natural canopy. The leopard walks smoothly and gracefully on all fours from the right side of the frame toward the left. Its large paws step rhythmically over a textured forest floor of dry brown leaves and low green ferns. With each fluid stride, its shoulder muscles ripple visibly beneath its spotted fur. The leopard keeps its head slightly lowered, its intense gaze fixed straight ahead, while its long tail sways gently behind it to maintain balance as it seamlessly navigates the vibrant surroundings.

overall soundscape: A continuous, gentle rustle of low-lying brush is clearly heard as the animal moves through the vegetation. Distinct, rhythmic crunches and soft thuds are audible in the foreground each time the leopard's heavy paws compress the dry leaves and twigs on the ground. A faint ambient breeze and occasional distant bird chirps play in the background, creating a serene but untamed natural atmosphere.

non diegetic music: A low, sustained cello drone with a slow, subtle rhythmic bass pulse, creating a tense and focused wildlife documentary atmosphere without any dramatic swell.

\vspace{6pt}
\textbf{Figure 8/9 – Video Examples.}
\begin{enumerate}[leftmargin=1.2em,itemsep=2pt]
  \item Single continuous 5.167-second photorealistic shot at natural speed. On a quiet green lawn, a small golden-brown dog watches one small white ball moving slowly toward it. The dog makes one small jump, gently catches the ball in its mouth, and lands on the grass. The dog then stands still, holding the ball.

Medium-wide shot showing the whole dog and the ball throughout the action. Locked camera, soft natural daylight, simple background, consistent dog appearance and ball shape. Sound: soft footsteps on grass, a faint rustle, and quiet outdoor ambience. No cuts, zoom, readable text, logos, watermark, speech, or music.

  \item A reindeer walks slowly through a snowy clearing beneath a broad green aurora. Frosted branches frame its dark silhouette and its breath forms a pale cloud. Wide low-angle composition, gentle tracking movement, crisp nighttime atmosphere, one continuous cinematic shot.
\end{enumerate}

\textbf{Figure 11 – Video Examples.}
\begin{enumerate}[leftmargin=1.2em,itemsep=2pt]
  \item One continuous 5-second photorealistic shot at natural speed. An adult gray elephant stands in a sunlit clearing. One small vivid red butterfly flutters in a slow, short arc directly in front of the elephant's raised trunk, then lands on the exposed tip. The elephant holds its trunk steady while the butterfly opens and closes its wings. A steady medium-wide camera keeps the larger subject and the small subject in the frame throughout the interaction. Soft natural lighting. Subtle natural ambience and quiet sounds from the interaction.

  \item One continuous 5-second photorealistic shot at natural speed. A full-grown gray tabby cat crouches on a matte blue rug. A single tiny bright yellow toy mouse with a short cloth tail rests on the rug directly in front of its paw. The cat gently taps the toy once. The toy slides a short distance across the rug and comes to rest in full view, while the cat follows it with its eyes. A steady medium-wide camera keeps the larger subject and the small subject in the frame throughout the interaction. Soft natural lighting. Subtle natural ambience and quiet sounds from the interaction.

  \item One continuous 5-second photorealistic shot at natural speed. An adult cream-colored alpaca stands still in a quiet grassy field. A single small crimson maple leaf gently spirals down past the alpaca’s muzzle and lands on a bare patch of soil in front of it. The alpaca slowly lowers its head and looks at the intact leaf on the ground. A steady medium-wide camera keeps the larger subject and the small subject in the frame throughout the interaction. Soft natural lighting. Subtle natural ambience and quiet sounds from the interaction.
\end{enumerate}

\vspace{6pt}
\textbf{Figure 17 -- Video Examples.}
\begin{enumerate}[leftmargin=1.2em,itemsep=2pt]
  \item integrated multimodal description: [Shot 1] 3D-animated, a medium shot from a slightly low angle, the camera executes a slow Push In on a man and a dolphin underwater. The man stands firmly on a sandy ocean floor bathed in an expansive, deep blue background, with shimmering underwater light caustics filtering down from the unseen surface above. He wears a bulky green diving suit secured by a sturdy brown belt around his waist, topped with a large, vintage copper diving helmet featuring a clear glass faceplate. In his thick-gloved hands, he tightly grips a textured, woven rope that extends straight upwards out of the frame. A sleek grey dolphin swims effortlessly next to his right side, its body gently undulating in the current. The dolphin rapidly opens and closes its beak, bobbing its head playfully in front of the diver's helmet as if actively speaking to him. Visible through the glass viewport, the man's eyes widen significantly and his jaw slightly drops, his face registering a vivid, surprised expression at the creature's communicative behavior. A steady stream of tiny, translucent bubbles rises from the helmet's exhaust valve, drifting upward into the endless blue water.
    \newline
    overall soundscape: A continuous, muffled underwater ambience dominates the scene, marked by the rhythmic, heavy hiss of a diving regulator and the distinct, bubbly gurgle of exhaled air. The rapid, high-pitched squeaks and clicking chatter of the dolphin are clearly heard in the foreground, accompanied by the gentle, sweeping swish of displaced water as its tail swats.
    \newline
    non diegetic music: Soft, ambient synthesizer pads, slow tempo, layered with gentle, echoing harp plucks that create a whimsical and mysterious aquatic atmosphere, no swell.

  \item integrated multimodal description: [Shot 1] Cinematic, close-up shot, the camera tracks right to maintain a tight focus on a joyful man in his mid-30s wearing a crisp dark navy suit and a silver tie. He is in the middle of affectionately hugging a young girl in a red velvet dress. The warmly lit background features rich, heavy red velvet curtains and the out-of-focus glow of a decorated Christmas tree, its yellow fairy lights casting a soft golden rim light across the subjects' hair. The man beams with a wide, open-mouthed smile, his eyes crinkling with intense happiness. He quickly releases the young girl and pivots his upper body. The camera fluidly tracks his movement as he immediately wraps his arms around a woman in an emerald green silk blouse, his shoulders shaking in a visible laugh as they embrace. Unbroken in his festive momentum, the man releases the first woman and turns further right, opening his arms to pull a second smiling woman wearing a burgundy knit sweater into a warm hug. The tight framing remains locked on the man's highly animated, glowing face and shifting shoulders throughout the rapid, continuous sequence of greetings.
    \newline
    overall soundscape: A soft indoor room tone establishes the space. The distinct, loud rustle of a suit jacket and a soft physical thud are clearly heard as the man embraces the young girl. A pronounced, joyful masculine chuckle dominates the foreground, blending seamlessly with the continuous swish of silk and wool clothing. The soft shuffle of dress shoes shifting on a floor is audible, followed by quick, successive soft impacts of bodies meeting and further fabric friction as he rapidly transitions into the next two hugs.
    \newline
    non diegetic music: Gentle acoustic guitar strumming paired with a steady, subtle jingle of sleigh bells, moderate tempo, creating a warm and completely instrumental festive backdrop.

  \item integrated multimodal description: [Shot 1] Cinematic, medium wide shot, the camera pushes in at a slow speed through a pitch-dark room heavy with atmospheric haze. Brilliant green laser lights slice through the fog, sweeping continuously back and forth across the foreground and midground. In the far background, a steady, deep red wash light softly illuminates the rough texture of an industrial wall. Three young adults stand in the midground, moving rhythmically in the low light. On the left, a young man of average build with short dark hair wears a neon-yellow glow-in-the-dark windbreaker and glowing white sneakers. In the center, a young woman with a high ponytail wears a neon-pink UV-reactive tank top and reflective silver pants. On the right, another young man with a shaved head is dressed in a glowing neon-green geometric-patterned t-shirt. As the green lasers pan across the room, the vibrant colors of their clothing fluoresce intensely against the surrounding blackness. The central woman sways her hips and raises her arms gracefully, her silver pants reflecting the sweeping green beams. The man on the left steps side-to-side, his crisp neon-yellow jacket rustling visibly, while the man on the right bobs his shoulders energetically. The dynamic interplay of the moving lasers and the glowing garments creates a vibrant, high-energy atmosphere as the camera steadily advances.
    \newline
    overall soundscape: A low, resonant room tone establishes the cavernous space, accompanied by the distinct, rhythmic squeaking of rubber sneakers shuffling on a hard floor. The crisp, pronounced rustling of nylon fabric is clearly heard in the foreground as the man in the windbreaker steps side-to-side, while a faint, continuous electrical hum from the laser projectors buzzes in the background.
    \newline
    non diegetic music: An energetic electronic dance track, mid-tempo, featuring a heavy, driving kick drum and a pulsing synthesized sub-bass, setting a vibrant club-like mood without any vocals.

  \item integrated multimodal description: [Shot 1] Cinematic, close-up shot, static camera. An adult penguin with sleek, waterproof feathers of contrasting black and white and a bright orange-yellow patch near its throat stands mid-frame. Directly in front of it, a smaller, fluffy chick with dense, charcoal-brown down feathers stands in the background, facing the adult. The adult penguin leans forward, its dark beak parted slightly as it gently regurgitates food into the mouth of the chick. The chick tilts its head back, opening its yellow-lined beak wide to receive the nourishment. The background features a soft, bokeh-blurred texture of icy, pale blue and snowy white, suggesting a natural Antarctic environment. The adult penguin’s head moves in a subtle, rhythmic swaying motion during the feeding process, while the chick vibrates its wings slightly in anticipation. Natural, bright, diffused daylight illuminates the scene, catching the glossy sheen on the adult's feathers.
    \newline
    overall soundscape: The soft, crunching sound of snow underfoot is heard faintly in the distance, followed by the rhythmic, wet, clicking sounds of the adult penguin's beak as it interacts with the chick. The quiet, high-pitched, insistent cheeping of the chick is audible throughout the scene, blending with the sound of wind whistling softly across the ice.
    \newline
    non diegetic music: N/A

  \item integrated multimodal description: [Shot 1] Cinematic, close-up shot, static framing. A freshly baked, golden-brown pie with a crimped crust and a deep, dark fruit filling sits on a weathered, circular metal tray. A pair of hands belonging to an adult wearing a cream-colored knit sweater sleeve enters the frame from the right. The person uses a bright lime-green plastic spoon to dollop a generous mound of thick, white whipped cream onto the center of the pie. The camera holds as the person carefully spreads the cream in a circular motion, smoothing it across the textured fruit surface. The background consists of a soft-focus, clean kitchen counter with a light marble pattern, illuminated by warm, overhead natural light coming from the left. A small smudge of cream drops onto the edge of the metal tray as the hand continues to swirl the spoon.
    \newline
    overall soundscape: The soft, rhythmic scraping of the green plastic spoon against the crust is clearly heard, followed by the faint, wet smacking sound of the whipped cream being spread. These sounds are accompanied by a subtle, crisp clink of the metal spoon hitting the edge of the metal tray near the end of the motion.
    \newline
    non diegetic music: N/A

  \item integrated multimodal description: [Shot 1] 3D-animated, a tracking shot that follows two small blue birds with bright, glossy plumage as they fly in synchronized harmony through a clear blue sky. The camera tracks the birds from the center left toward the right midground, keeping their synchronized flight centered in the frame. Bright, natural sunlight beams from the upper right, casting soft, warm highlights on their blue wings as they flap rhythmically in perfect unison. Below and behind them, a vast, serene landscape unfolds, featuring a lush canopy of vibrant green trees and towering mountain peaks in the far background. As the birds glide forward, a thick, textured brown tree branch enters the right side of the frame. Nestled securely on the branch is a tightly woven nest made of brown twigs, containing two smooth, pristine white eggs. The birds slightly angle their bodies and slow their forward momentum, their wings fluttering more rapidly as they joyfully approach the nest, preparing to land beside the eggs.
    \newline
    overall soundscape: A gentle, continuous ambient breeze is clearly heard in the background, layered with the distinct, rhythmic swoosh and flutter of small bird wings flapping in synchronization. A faint, crisp rustle of dry leaves and twigs sounds in the foreground as the birds hover near the wooden branch.
    \newline
    non diegetic music: A slow-tempo, serene orchestral piece featuring a bright solo flute playing a cheerful, gentle melody, supported by soft, sustained harp plucks underneath with no dynamic swell.

\end{enumerate}

\vspace{6pt}
\textbf{Figure 18 -- Video Examples.}
\begin{enumerate}[leftmargin=1.2em,itemsep=2pt]

  \item integrated\_multimodal\_description: [Shot 1] Cinematic, close-up shot, static camera. An adult penguin with sleek, waterproof feathers of contrasting black and white and a bright orange-yellow patch near its throat stands mid-frame. Directly in front of it, a smaller, fluffy chick with dense, charcoal-brown down feathers stands in the background, facing the adult. The adult penguin leans forward, its dark beak parted slightly as it gently regurgitates food into the mouth of the chick. The chick tilts its head back, opening its yellow-lined beak wide to receive the nourishment. The background features a soft, bokeh-blurred texture of icy, pale blue and snowy white, suggesting a natural Antarctic environment. The adult penguin’s head moves in a subtle, rhythmic swaying motion during the feeding process, while the chick vibrates its wings slightly in anticipation. Natural, bright, diffused daylight illuminates the scene, catching the glossy sheen on the adult's feathers.
    \newline
    overall\_soundscape: The soft, crunching sound of snow underfoot is heard faintly in the distance, followed by the rhythmic, wet, clicking sounds of the adult penguin's beak as it interacts with the chick. The quiet, high-pitched, insistent cheeping of the chick is audible throughout the scene, blending with the sound of wind whistling softly across the ice.
    \newline
    non\_diegetic\_music: N/A

  \item integrated\_multimodal\_description: [Shot 1] Cinematic, close-up shot, static framing. A freshly baked, golden-brown pie with a crimped crust and a deep, dark fruit filling sits on a weathered, circular metal tray. A pair of hands belonging to an adult wearing a cream-colored knit sweater sleeve enters the frame from the right. The person uses a bright lime-green plastic spoon to dollop a generous mound of thick, white whipped cream onto the center of the pie. The camera holds as the person carefully spreads the cream in a circular motion, smoothing it across the textured fruit surface. The background consists of a soft-focus, clean kitchen counter with a light marble pattern, illuminated by warm, overhead natural light coming from the left. A small smudge of cream drops onto the edge of the metal tray as the hand continues to swirl the spoon.
    \newline
    overall\_soundscape: The soft, rhythmic scraping of the green plastic spoon against the crust is clearly heard, followed by the faint, wet smacking sound of the whipped cream being spread. These sounds are accompanied by a subtle, crisp clink of the metal spoon hitting the edge of the metal tray near the end of the motion.
    \newline
    non\_diegetic\_music: N/A

  \item integrated\_multimodal\_description: [Shot 1] 3D-animated, a tracking shot that follows two small blue birds with bright, glossy plumage as they fly in synchronized harmony through a clear blue sky. The camera tracks the birds from the center left toward the right midground, keeping their synchronized flight centered in the frame. Bright, natural sunlight beams from the upper right, casting soft, warm highlights on their blue wings as they flap rhythmically in perfect unison. Below and behind them, a vast, serene landscape unfolds, featuring a lush canopy of vibrant green trees and towering mountain peaks in the far background. As the birds glide forward, a thick, textured brown tree branch enters the right side of the frame. Nestled securely on the branch is a tightly woven nest made of brown twigs, containing two smooth, pristine white eggs. The birds slightly angle their bodies and slow their forward momentum, their wings fluttering more rapidly as they joyfully approach the nest, preparing to land beside the eggs.
    \newline
    overall\_soundscape: A gentle, continuous ambient breeze is clearly heard in the background, layered with the distinct, rhythmic swoosh and flutter of small bird wings flapping in synchronization. A faint, crisp rustle of dry leaves and twigs sounds in the foreground as the birds hover near the wooden branch.
    \newline
    non\_diegetic\_music: A slow-tempo, serene orchestral piece featuring a bright solo flute playing a cheerful, gentle melody, supported by soft, sustained harp plucks underneath with no dynamic swell.

\end{enumerate}

\vspace{6pt}
\textbf{Figure 19 -- Video Examples.}
\begin{enumerate}[leftmargin=1.2em,itemsep=2pt]
  \item integrated multimodal description: [Shot 1] Cinematic, framing the scene in a low-angle close-up, the camera slowly pans right across a vast, desolate landscape. The immediate foreground is dominated by dry, parched, light brown ground entirely covered in a network of deep, numerous cracks. Intense, direct sunlight beams down from overhead, casting stark, jagged shadows into the deep fissures of the baked earth. As the camera's slow horizontal pivot continues, the expansive depth of the terrain is revealed, showcasing a massive, darker brown mountain range resting silently in the distant background. A completely clear, vibrant blue sky stretches over the jagged peaks, devoid of any clouds. The environment remains completely still, exhibiting absolutely no visible signs of life, vegetation, or movement across the arid expanse as the steady camera motion emphasizes the sheer emptiness of the valley.
    \newline
    overall soundscape: A continuous, low-pitched howl of a dry wind sweeping across the open plains dominates the ambient foreground. Beneath the wind, a faint, subtle rustling of loose sand and dry dust grains shifting against the cracked earth is distinctly heard, maintaining a sparse, lifeless acoustic environment entirely devoid of human, animal, or mechanical noise.
    \newline
    non diegetic music: Sparse, low-frequency ambient drone, very slow tempo, featuring a sustained, deep synthesized sub-bass tone that hovers quietly to underscore the vast, empty desolation of the landscape.

  \item integrated multimodal description: [Shot 1] Cinematic, a slow push-in wide shot over a crystal-clear river, revealing smooth, varied-colored river stones resting on the shallow riverbed beneath the rippling surface. The bright midday sun shines directly from above, creating dazzling, dancing reflections across the gentle water currents. On the grassy right bank of the river stands a lone fisherman. He is an adult male wearing a faded olive-green canvas bucket hat, a red-and-black plaid flannel shirt, and dark brown waterproof chest waders. He stands in a relaxed but focused posture, holding a long, slender black carbon-fiber fishing rod straight out over the water with both hands. The thin, translucent fishing line cuts sharply down into the sparkling river. The man subtly shifts his weight and slightly adjusts his right-hand grip on the cork handle of the rod, his face shaded by the hat brim as he stares intently at the water's surface. A gentle breeze rustles his loose flannel sleeves, and the camera continues its smooth, deliberate push-in forward along the river, capturing the bright, sunlit landscape and the quiet physical presence of the fisherman.
    \newline
    overall soundscape: The continuous, pronounced rush of the clear river flowing over shallow stones dominates the foreground, accompanied by the crisp, rhythmic bubbling of water lapping against the grassy riverbank. A gentle breeze creates a soft, continuous rustle through unseen foliage, layered with the subtle, clearly heard friction of heavy cotton fabric as the man shifts his weight and slightly adjusts his grip on the cork rod handle.
    \newline
    non diegetic music: Solo acoustic guitar, slow tempo, playing sparse, fingerpicked arpeggios that sustain softly and maintain a steady, quiet dynamic throughout.

  \item integrated multimodal description: [Shot 1] Cinematic, MCU, static shot. A pale human hand enters the frame from the lower right, holding a small, textured crust of bread between the thumb and index finger. Perched on a weathered, moss-covered wooden branch in the midground center is a small sparrow with brown and grey mottled feathers. The background features a rustic, dark-stained wooden slat fence partially obscured by soft-focus, vibrant green foliage and leafy branches. As the sparrow leans forward, it briskly pecks at the offered bread, its small black beak clicking against the crust. After three rapid pecks, the sparrow suddenly spreads its wings, its feathers fluttering, and takes flight, exiting the frame toward the upper left corner of the screen, leaving the hand holding the remaining crumb steady in the sunlight.
    \newline
    overall soundscape: The ambient sound of a gentle breeze rustling through leaves is clearly heard, followed by the distinct, sharp, rhythmic clicking sounds of the bird's beak tapping against the dry bread. The soft, rapid flapping of wings is audible as the sparrow takes off, fading into the ambient garden atmosphere.
    \newline
    non diegetic music: N/A

  \item integrated multimodal description: [Shot 1] Cinematic, close-up, static shot focusing on a dark, heavy skillet set atop a stovetop in a softly lit kitchen. Inside the hot pan, a mound of freshly sliced brown and white mushrooms is actively cooking, their surfaces glistening with hot oil. An off-screen person's hand enters the frame from the right, gripping a smooth wooden spatula. The spatula gently stirs and folds the mushrooms, mixing them with small, translucent pieces of minced onions and specks of fresh green herbs. Steam rises gently from the sizzling ingredients, catching the warm, directional overhead light from a range hood. The background is softly blurred out of focus, revealing subtle hints of a warm-toned tiled kitchen backsplash, keeping the viewer's absolute focus on the browning edges of the mushrooms and the continuous, rhythmic stirring motion.
    \newline
    overall soundscape: A continuous, loud sizzle and crackle of hot oil dominates the foreground, accompanied by the distinct, rhythmic scraping and wooden clacking of the spatula against the surface of the pan. The subtle, moist sound of mushrooms tumbling and searing mixes with the low, steady ambient hum of a kitchen exhaust fan in the background.
    \newline
    non diegetic music: N/A

  \item integrated multimodal description: [Shot 1] Cinematic, CU, static shot of a well-worn black cast iron pot resting on a gas stove burner. Inside the pot, chunks of seared, browned pork belly glisten with a light glaze of rendered fat. A generous dusting of fine white cornstarch is visible coating the meat and pooled slightly at the bottom. A smooth, light-toned wooden spoon held by an unseen hand enters the frame from the top right, pressing into the ingredients and folding the meat over to incorporate the powder. The powdery white starch shifts into the dark glaze, creating a thick, bubbling emulsion as the spoon scrapes the textured bottom of the pot. Warm, directional culinary lighting from the side highlights the steam rising from the surface and emphasizes the porous texture of the browned meat and the fine particles of the starch.
    \newline
    overall soundscape: The crisp, high-pitched scraping of the wooden spoon against the heavy cast iron pot is clearly audible, rhythmic and sharp. Beneath the scraping, a low, consistent, and wet simmering sizzle from the rendered fat creates a warm, bubbling texture that remains dominant throughout the shot.
    \newline
    non diegetic music: N/A

  \item integrated multimodal description: [Shot 1] Cinematic, close-up, static shot. A person's hands are center-frame, meticulously tossing a fresh salad in a vibrant, glossy red ceramic bowl. The person has well-manicured nails coated in a soft, bubblegum-pink polish, and a thin, delicate gold ring rests on the ring finger of their left hand. The salad consists of crisp, dew-dusted dark green spinach leaves and lighter, ruffled butter lettuce, with small droplets of vinaigrette visible on the foliage. The red bowl sits firmly on a clean, white marble countertop with subtle gray veining. In the blurred background, a white ceramic plate is partially visible, catching soft, natural daylight coming from the left. The hands move with a rhythmic, folding motion, lifting the greens from the bottom of the bowl and flipping them over to ensure an even distribution, fingers carefully avoiding crushing the delicate leaves.
    \newline
    overall soundscape: The crisp, audible rustling and gentle snapping of fresh lettuce leaves is heard throughout the clip as the person mixes the salad, accompanied by the distinct, soft, wet clinking of the greens against the hard ceramic interior of the red bowl.
    \newline
    non diegetic music: N/A

  \item integrated multimodal description: [Shot 1] Cinematic, medium shot, static. In a sun-drenched, modern kitchen, a man in a black cotton t-shirt (S1) stands at the granite countertop, carefully tilting a high-speed blender base to pour a thick, pale-yellow creamy smoothie into a clear glass. Beside him, slightly blurred in the background-left, a man in a heather-gray polo shirt (S2) watches the pour with interest, his hands resting on the edge of the counter. The kitchen background features a large window with soft daylight filtering through sheer white curtains, illuminating an organized array of stainless steel canisters, a wooden cutting board, and a small potted herb plant on the sill. As the liquid fills the glass, the man in the black shirt (S1) adjusts his grip on the blender jar, the smooth motion catching the soft, diffused natural light. The man in the gray shirt (S2) leans in slightly, nodding while his lips move in quiet speech as he observes the viscous liquid settling into the glass.
    \newline
    overall soundscape: The soft, rhythmic glug-glug sound of the creamy liquid filling the glass is clearly heard in the foreground. A distinct, light metallic clink occurs as the blender base momentarily brushes the rim of the glass, followed by the faint, ambient sound of distant birds chirping through the open window.
    \newline
    non diegetic music: A light, acoustic guitar melody plays at a relaxed tempo, featuring crisp finger-plucking patterns and a subtle, warm reverb that fills the ambient space.

\end{enumerate}

\vspace{6pt}
\textbf{Figure 20 -- Video Examples.}
\begin{enumerate}[leftmargin=1.2em,itemsep=2pt]
  \item integrated multimodal description: [Shot 1] Cinematic, close-up, the camera holds a static shot on a smooth black surface where baking preparation is underway. A clear glass mixing bowl sits on the right, and a glass measuring cup filled with fine white flour rests on the left. The fair-skinned right hand of an off-screen person, with the cuff of a dark grey cotton sweater visible, enters the frame holding a bright red plastic spoon. The hand dips the red spoon into the measuring cup, scoops up a heaping mound of the white flour, and steadily carries it over to the mixing bowl. The wrist twists to tilt the spoon, smoothly pouring the powdery flour into the bowl, where it forms a soft white peak. Warm overhead lighting casts soft, curved reflections on the glass rims and vividly highlights the stark red of the spoon and the bright white flour against the dark background.
    \newline
    overall soundscape: A quiet ambient room tone is present. A distinct, dry rustle is clearly heard as the red plastic spoon scoops into the powdery flour, accompanied by a light, sharp scrape of plastic against the glass measuring cup. This transitions into a soft, breathy swoosh and a gentle patter as the flour is poured from the spoon and settles into the glass bowl.
    \newline
    non diegetic music: N/A

  \item integrated multimodal description: [Shot 1] Cinematic, MWS, tracking shot following a motorcycle rider (S1) from behind as they cruise down a paved, rain-slicked road. The rider (S1) is wearing a glossy cobalt blue full-face helmet and a black leather jacket, balanced on a matte-grey sport motorcycle. Directly ahead, a white sedan (the vehicle from Shot 1) moves at a steady pace, its rear tires kicking up a fine mist from the wet asphalt. To the sides, the road is lined with tall, mature green trees with dappled shadows cast across the shoulder. In the distance, other civilian cars are visible in the opposing lane. The camera maintains a consistent, steady distance from the rider, capturing the high-contrast lighting of a clear, bright day with the sun glinting off the motorcycle's handlebars and the car's rear bumper. The rider shifts their weight slightly to navigate a gentle curve as the sunlight catches the water droplets on the road surface, creating brilliant highlights.
    \newline
    overall soundscape: The steady, rhythmic drone of the motorcycle engine is dominant in the foreground, accompanied by the distinct hiss of tires rolling over wet asphalt. A soft, rushing wind sound is audible against the helmet, punctuated by the faint, rhythmic mechanical click of the chain and the occasional distant hum of traffic from the passing cars.
    \newline
    non diegetic music: N/A

  \item integrated multimodal description: [Shot 1] 3D CG, a medium shot of a whimsical cartoon green dragon with smooth, rubbery scales, vibrant pink leathery wings, and small pink spiral horns perched upon a jagged, moss-covered brown rock in the foreground. The dragon tilts its head upward to gaze at a bright blue sky filled with soft, puffy white clouds that drift slowly in the background. The camera holds a static shot while the dragon inhales deeply, its chest expanding, before it opens its mouth to exhale a concentrated, swirling fireball of bright pink energy that flickers with internal luminescence and emits tiny embers, illuminating its face with a warm, rosy glow.
    \newline
    overall soundscape: A gentle, constant breeze rustles the dry moss on the rock, followed by a sharp, rhythmic intake of breath from the dragon. This transitions into the distinct, crackling hiss of the fireball as it erupts, accompanied by the faint, high-pitched whistling of flame and tiny popping sounds of embers dissipating in the air.
    \newline
    non diegetic music: A light, whimsical orchestral arrangement featuring a solo flute and playful xylophone taps, maintaining a steady, bouncy tempo that complements the magical action on screen.

  \item integrated multimodal description: [Shot 1] Cinematic, wide shot, the camera executes a smooth arc shot around a towering lighthouse on a rugged coastline. The lighthouse is painted brilliant white with bold black horizontal stripes, topped with a glass lantern room and a dark metal dome. It stands prominently on dark, jagged coastal rocks dotted with patches of vibrant green grass and low coastal shrubs, all set against a clear, cloudless blue sky. Natural, bright sunlight illuminates the scene, casting sharp, distinct shadows across the uneven terrain. In the foreground, the deep blue ocean swells and recedes, with gentle waves continuously crashing against the rocky shore, sending up bursts of fine white sea spray. As the camera smoothly arcs counterclockwise around the structure, the shifting perspective reveals different angles of the striped tower and a sweeping, comprehensive view of the vast oceanic horizon in the background.
    \newline
    overall soundscape: The continuous, loud crash of ocean waves hitting the rocks dominates the foreground, transitioning into the distinct hissing and splashing of sea spray and receding water. A steady, audible coastal wind sweeps through the scene, accompanied by the distant, sharp chirps and cries of seagulls.
    \newline
    non diegetic music: Slow-tempo, sustained ambient strings with a gentle, majestic swell, providing a serene atmospheric backdrop with no percussion.

  \item integrated multimodal description: [Shot 1] Cinematic, starting with a close-up shot on a rustic treehouse built directly into the thick, textured brown trunk of a massive tree. The tight framing captures a weathered wooden door and small glass windows set into the timber. A sturdy wooden deck extends outward from the base, with a small, varnished wooden rowboat secured tightly to the railing by thick hemp ropes. The camera begins a steady pull out, physically retreating to widen its perspective and reveal the entire treehouse structure. As the space opens up in the frame, three large, bright white canvas sails are revealed above, firmly rigged to the upper branches and billowing outward, giving the entire wooden dwelling the distinct appearance of an airborne sailing ship. The camera then smoothly transitions into a continuous zoom out, pulling the viewer further back to expose the wider environment. Tall, leafy green pine and oak trees form a dense forest canopy completely surrounding the ship-like treehouse, all set against a vast, clear blue sky flooded with bright, natural daylight that casts crisp, dynamic shadows across the white canvas sails and the wooden deck.
    \newline
    overall soundscape: Ambient chirping of forest birds continuously echoes softly in the background, layered with the distinct, pronounced rustling of dense green leaves blowing in the wind. A deep, heavy creaking of solid timber under tension is clearly heard in the midground, accompanied by the loud, rhythmic flapping and snapping of thick canvas sails forcefully catching the steady breeze.
    \newline
    non diegetic music: Acoustic fingerstyle guitar playing rhythmic arpeggios at a moderate tempo, supported by sustained, airy orchestral string chords that gradually increase in volume, with no percussion.

  \item integrated multimodal description: [Shot 1] Cinematic, a medium shot from a low angle shows a diverse group of four young adults sitting on a grassy hill overlooking a sprawling cityscape. The group consists of a woman in a sage green cotton hoodie, a man in a navy blue zip-up jacket, a woman in a mustard yellow sweater, and a man in a black denim jacket. They are perched on dry, pale yellow grass, with the blurred architecture of the city—a dense mix of grey concrete mid-rises, orange-tiled roofs, and winding dark asphalt roads—spreading out behind them under a heavy, overcast sky. The camera pans slowly to the right, orbiting the group to reveal them from multiple angles; the man in the navy jacket holds a silver smartphone up to take a picture of the view, while the woman in the yellow sweater leans forward with her hands resting on her knees. The lighting is soft and diffuse, typical of a cloudy afternoon, casting minimal shadows and highlighting the muted, desaturated tones of their casual attire against the sprawling urban backdrop.
    \newline
    overall soundscape: The ambient sound of a low-frequency city hum is audible in the background, layered with the rustle of wind through dry grass. The distinct mechanical click of a smartphone shutter is heard twice as the subjects take photos, followed by the muffled, rhythmic crunch of dry stalks under shifting weight.
    \newline
    non diegetic music: A minimal, slow-tempo track featuring a sustained, atmospheric ambient synthesizer pad and a faint, solitary acoustic guitar pluck, providing a neutral and observational tone.

  \item integrated multimodal description: [Shot 1] Cinematic, wide shot with a continuous, slow push in on a massive planet suspended in the vastness of space. The planet, dominating the center of the frame, features a highly textured surface characterized by sweeping bands of stark white atmosphere and rugged, deep red continental crusts. An intensely bright, sun-like light source shines from off-screen to the right, casting a brilliant, glowing illumination over the planet's right hemisphere. This strong directional light creates stark shadows and clearly highlights the intricate ridges, craters, and swirling storm patterns along the terminator line where the light sharply transitions into the pitch-black shadow of the left hemisphere. As the camera pushes in, the planet steadily rotates on its axis, bringing new red and white geographical features out of the darkness and into the glaring light, shifting the perspective of the illuminated surface. The deep background is a rich, dark cosmic tapestry, densely filled with glowing stars of varying brightness and framed by ethereal, sweeping clouds of faint violet and deep blue nebulae.
    \newline
    overall soundscape: A continuous, deep, low-frequency rumble dominates the foreground, conveying the immense scale and mass of the rotating celestial body. This steady, resonant vibration is accompanied by an oscillating, ethereal hum and a faint, airy hiss resembling cosmic winds, all maintaining a consistent intensity throughout.
    \newline
    non diegetic music: Ambient synthesizer score, slow tempo, featuring sustained deep bass pads and shimmering, slowly evolving high-frequency electronic chords that create an atmosphere of vastness.

\end{enumerate}

\vspace{6pt}
\textbf{Figure 21 -- Video Examples.}
\begin{enumerate}[leftmargin=1.2em,itemsep=2pt]
  \item integrated multimodal description: [Shot 1] Cinematic, CU, static shot. Three thick, succulent chicken thighs rest on a stainless steel grill grate, with deep, charred black grill marks etched across their surfaces. The meat is coated in a vibrant reddish-brown dry rub, consisting of paprika, chili flakes, and coarse salt, which darkens into a rich mahogany as the heat penetrates. Droplets of clear fat bead on the surface of the chicken, glistening under the warm, natural sunlight filtering from the upper left. In the blurred background, a weathered red brick wall with visible mortar lines stretches across the frame, providing a textured, rustic outdoor context. As the fat renders, the chicken curls slightly, and faint, wispy tendrils of white smoke curl upward from the edges of the meat, dispersing quickly into the open air.
    \newline
    overall soundscape: The scene is dominated by a steady, aggressive sizzling sound of rendered fat hitting the hot metal grate, with an occasional sharp crackle and pop from the spices. A soft, airy outdoor ambient layer hums in the background, subtly grounding the scene in an open-air environment.
    \newline
    non diegetic music: N/A

  \item integrated multimodal description: [Shot 1] Cinematic, close-up shot with a static camera. A sharp steel chef's knife is actively slicing a vibrant red onion on a thick, dark-grained wooden cutting board. Only the fingertips of a person guiding the onion and the hand gripping the knife handle are partially visible at the edges of the frame. The camera focus is razor-sharp and shallow, highlighting the glossy, wet texture of the exposed onion layers and the striking color contrast between the deep purple outer rings and the stark white interior. The knife presses down rhythmically, cutting the onion into perfectly thin, translucent rings that gently separate and fall slightly to the side on the board. Bright, directional side lighting illuminates the scene, enhancing the translucency of the freshly cut rings and casting crisp micro-shadows on the textured wood. Prominent text overlays in a bold, white font are superimposed across the center of the screen, standing out sharply against the vivid background of the onion slices, reading verbatim "Contains flavonoids, anthocyanin, and fisetin".
    \newline
    overall soundscape: The pronounced, crisp crunch of a sharp blade slicing through fresh, wet onion layers dominates the foreground. Each slice is immediately followed by the dull, rhythmic thud of the steel knife making contact with the dense wooden cutting board, accompanied by a faint, clean ambient room tone.
    \newline
    non diegetic music: A light, upbeat instrumental featuring subtle acoustic guitar picking and soft marimba, moderate tempo, providing a clean, instructional atmosphere suitable for a food documentary.

  \item integrated multimodal description: [Shot 1] Cinematic, a MCU, static shot of a baby with fine, light-colored hair, wearing a bright red cotton shirt, lying comfortably on a plush, cream-colored fabric surface in a dimly lit, soft-toned room. The baby has a white silicone pacifier held firmly in his mouth as he gazes directly into the camera lens with wide, curious eyes. After a moment of stillness, the baby slowly turns his head to the right, his eyelids gradually drooping until they are firmly closed, transitioning into a deep, peaceful sleep with his head resting gently against the soft textile background.
    \newline
    overall soundscape: The scene is filled with the soft, muffled ambient texture of a quiet room, punctuated by the rhythmic, faint sound of the baby's steady breathing that becomes more pronounced and melodic as he drifts into sleep. There is a very soft, barely audible rustle of cotton fabric against the plush surface each time the baby shifts his head.
    \newline
    non diegetic music: A gentle, minimalist lullaby melody composed of a solo celesta, playing at a slow, calming tempo with a soft, rounded attack that sustains each note into the silence.

  \item integrated multimodal description: [Shot 1] Cinematic, a wide shot captures a person (S1) kneeling on a black foam surfboard in the middle of a vast, calm ocean at sunset. The person (S1) is wearing a sleek, charcoal-grey neoprene wetsuit. The horizon is thick with layered, soft-edged clouds illuminated in hues of burnt orange, violet, and deep gold by the low-hanging sun. The camera performs a smooth tracking shot, following the person (S1) as they lean forward, rhythmically paddling their arms against the glassy surface of the dark blue water. As the motion continues, the person (S1) skillfully shifts their weight, placing their hands on the deck and popping up into a standing position, balancing with knees bent and arms extended for stability, while the camera maintains a steady focus on the gentle ripples spreading away from the board.
    \newline
    overall soundscape: The scene begins with the soft, rhythmic splash of hands entering the calm water, which is clearly audible and follows a steady cadence. As the person stands, the sound of the surfboard sliding across the surface creates a distinct, smooth swishing noise, followed by the quiet lapping of small waves against the hull of the board.
    \newline
    non diegetic music: A slow, minimalist ambient track featuring a sustained, warm synthesizer pad and a delicate, sparse acoustic guitar melody that mirrors the gentle movement of the ocean.

  \item integrated multimodal description: [Shot 1] Cinematic, a side-angle medium shot, the camera tracks alongside a young athletic woman riding a sleek black track bicycle at high speed. She is dressed in a tight-fitting black and white spandex cycling suit, complete with a white aerodynamic teardrop helmet and dark tinted sports sunglasses. Her body is hunched low over the drop handlebars in an aggressive, aerodynamic racing tuck, and her legs drive the pedals in a rapid, continuous blur. Her visible lower face shows intense concentration, with her jaw set firmly as she breathes rhythmically. Bright overhead stadium lighting casts sharp, crisp highlights across the smooth surface of her helmet and the glossy frame of the bike. Behind her, the background is heavily blurred with a shallow depth of field, revealing the sloped wooden boards of an indoor velodrome zipping past, along with indistinct, out-of-focus streaks of seated spectators in the sidelines. She maintains her furious pedaling pace, leaning slightly inward as the camera steadily holds her centered in the frame throughout the sprint.
    \newline
    overall soundscape: A continuous, loud whirring from the bicycle's aerodynamic wheels slicing through the air dominates the foreground, layered with the rapid, pronounced clicking of the bike's drivetrain and chain. Beneath this, an audible, low-pitched rumble reverberates from the thin tires rolling fast across the wooden track. A steady wash of muffled, echoing crowd cheers and ambient stadium murmurs fills the distant background, continuously blending with a sharp, rushing whoosh of wind passing by.
    \newline
    non diegetic music: A driving, high-energy electronic synthesizer bassline paired with a rapid, pulsing drum machine beat, fast tempo, driving relentless forward momentum and intense athletic focus.

  \item integrated multimodal description: [Shot 1] Cinematic, a medium shot from a low side angle, the camera tracks the movement of a man (S1) lying supine on a black-padded gym bench in a well-lit fitness center. The man (S1) is middle-aged with a muscular build, wearing a loose white cotton crew-neck t-shirt; a detailed, dark ink tribal tattoo covers his entire left forearm. His hands grip a chrome barbell loaded with several heavy black rubber-coated iron weight plates on either end. The background is a blurred, industrial-style gym floor with rows of stainless steel squat racks, stacks of colorful kettlebells, and the soft, cool-toned glow of overhead fluorescent strip lighting reflecting off the polished concrete floor. The man (S1) slowly lowers the barbell toward his chest, his triceps flexing under the strain, then pushes the weight upward until his arms are fully extended, repeating the rhythmic bench press motion while his breath hitches in a steady, controlled pattern.
    \newline
    overall soundscape: The rhythmic clanking of the metal barbell against the rack hooks is distinct and audible in the foreground, followed by the soft, friction-filled sliding sound of the man's white shirt rubbing against the synthetic leather of the bench. The faint, ambient hum of distant gym equipment motors and the distant, muffled sound of a weight plate hitting the floor are heard in the background.
    \newline
    non diegetic music: N/A

  \item integrated multimodal description: [Shot 1] Cinematic, bird's-eye view wide shot, the camera executes a smooth tracking shot from high above, following the path of a moving vessel. A lush, dense summer forest fills the landscape, its canopy thick with vibrant emerald-green leaves. Slicing through the dense foliage is a narrow, winding river with dark, opaque greenish-black water, hinting at profound depth and rich algae. A small, bright white motorboat travels steadily along the serpentine waterway. The boat features an open, empty deck with no visible people or animals aboard. As the boat maneuvers through the dark river, it carves a crisp, sharply defined foaming white wake that trails behind it, contrasting heavily against the dark water. Natural, bright overhead sunlight illuminates the stark white hull and the textured tops of the forest canopy, while casting deep, cool shadows along the sheltered riverbanks. The camera glides steadily forward above the treetops, maintaining the boat in the center of the frame as it rounds a gentle bend, while the uppermost branches of the trees sway slightly in the ambient wind.
    \newline
    overall soundscape: The steady, pronounced hum of a small outboard motor engine anchors the soundscape, accompanied by the continuous, distinct splash and churning of water as the boat cuts its wake. A soft, ambient rustle of leaves lightly brushing together provides a continuous background texture over the gentle rush of the river.
    \newline
    non diegetic music: Soft ambient synthesizer pads layered with a sparse, slow-tempo acoustic guitar melody, maintaining a gentle, sustained dynamic level throughout without any sudden swells.

\end{enumerate}

\vspace{6pt}
\textbf{Figure 22 -- Video Examples.}
\begin{enumerate}[leftmargin=1.2em,itemsep=2pt]
    \item One continuous five-second photorealistic landscape shot.
    From a fixed wide camera slightly above the shore, dark hexagonal
    basalt ledges fill the foreground and a calm gray-blue sea extends
    to the horizon. A single low wave breaks along the rocks from left
    to right. White foam spreads through the small channels and then
    drains back toward the sea. Soft overcast daylight, no people, no
    camera movement. Natural surf and wind only.

    \item A dignified elderly man with a full head of thick unruly
    silver-white hair, very bushy eyebrows, a dense long white beard
    and a thick mustache sits beside a large window in an old
    wood-paneled room. His weathered face has deep forehead lines,
    pronounced crow's feet, fine wrinkles around his eyes and detailed
    natural skin texture. In a chest-up three-quarter portrait, he
    slowly turns his head a little toward the camera and gives a small
    warm smile. Soft side light reveals individual hairs and facial
    creases; the entire head and beard remain in frame, with a plain
    knitted cardigan and a softly blurred wooden chair behind.
    Sound: faint breathing, a gentle clothing rustle and quiet indoor
    ambience. Single continuous five-second photorealistic shot at
    natural speed, fixed camera. One simple action, stable subject
    identity, realistic material detail and consistent lighting.
    No cuts, montage, captions, readable text, logos, watermark,
    speech, or music.

    \item One continuous 5-second photorealistic shot at natural speed.
    A woman in a navy sweater kneels beside a shallow still pond.
    She sets a single small toy sailboat with a bright orange sail
    upright on the water near the bank. The boat drifts slowly away
    from her hands for a short distance. The woman watches it and the
    orange sail remains in full view. A steady medium-wide camera
    keeps both subjects in the frame through the complete action.
    Soft natural lighting. Quiet natural ambience and clear sounds
    from the motion.
\end{enumerate}

\end{enumerate}

\end{tcolorbox}

\end{document}